\documentclass{article}

\usepackage{microtype}
\usepackage{graphicx}
\usepackage{subfigure}
\usepackage{booktabs} 
\usepackage{xspace}

\usepackage{hyperref}

\usepackage[preprint]{icml2026}

\usepackage{amsmath}
\usepackage{amssymb}
\usepackage{mathtools}
\usepackage{amsthm}
\usepackage{adjustbox}
\usepackage[capitalize,noabbrev]{cleveref}
\usepackage{thmtools}
\theoremstyle{plain}

\theoremstyle{definition}

\theoremstyle{remark}

\usepackage[most]{tcolorbox}
\usepackage{colortbl}
\definecolor{takeawaybg}{RGB}{238,238,248}
\definecolor{takeawayfg}{RGB}{76,79,178}
\definecolor{summarybg}{RGB}{234,245,236}
\definecolor{summaryfg}{RGB}{40,120,60}
\usepackage[most]{tcolorbox}
\usepackage{colortbl}
\definecolor{takeawaybg}{RGB}{238,238,248}
\definecolor{takeawayfg}{RGB}{76,79,178}
\definecolor{summarybg}{RGB}{234,245,236}
\definecolor{summaryfg}{RGB}{40,120,60}
\providecolor{spinpos}{RGB}{226,62,140}
\def\GV{0/0.15/1.10,1/0.95/1.30,2/1.75/1.00,3/0.55/0.55,4/1.40/0.45,5/0.05/0.05,6/0.90/-0.10,7/1.80/0.05}
\def\GE{0/1,1/2,0/3,1/3,1/4,2/4,3/4,3/5,5/6,3/6,4/6,4/7,2/7,6/7}
\newcommand{\Graph}[4]{%
  \def\S{#2}%
  \foreach \i/\x/\y in \GV {\coordinate (g\i) at (\x,\y);}
  \foreach \a/\b in #1 {%
    \pgfmathtruncatemacro\sa{{\S}[\a]}\pgfmathtruncatemacro\sb{{\S}[\b]}%
    \pgfmathtruncatemacro\iscut{(\sa!=2)&&(\sb!=2)&&(mod(\sa,2)!=mod(\sb,2))}%
    \ifnum\iscut=1 \draw[cutedge] (g\a) -- (g\b); \else \draw[uncutedge] (g\a) -- (g\b); \fi}
  \foreach \i in {0,...,7} {\pgfmathtruncatemacro\s{{\S}[\i]}\path[spin\s] (g\i) circle [radius=#4];}
  \foreach \i in {#3} {\ifnum\i>-1 \draw[Fcol, line width=1.1pt] (g\i) circle [radius=#4+1.7pt];\fi}}

\newtcolorbox{takeaway}[1][Takeaway]{enhanced, breakable, frame hidden, boxrule=0pt, arc=8pt,
  colback=takeawaybg, left=10pt, right=10pt, top=8pt, bottom=8pt,
  beforeafter skip balanced=6pt,
  before upper={\textcolor{takeawayfg}{\sffamily\bfseries #1:}\ }}
\newtcolorbox{summarybox}[1]{enhanced, breakable, frame hidden, boxrule=0pt, arc=8pt,
  colback=summarybg, left=10pt, right=10pt, top=8pt, bottom=8pt,
  beforeafter skip balanced=6pt,
  before upper={\textcolor{summaryfg}{\sffamily\bfseries #1:}\ }}
\definecolor{examplebg}{RGB}{252,235,243}
\definecolor{examplefg}{RGB}{176,46,108}
\newtcolorbox{examplebox}[1][Example]{enhanced, breakable, frame hidden, boxrule=0pt, arc=8pt,
  colback=examplebg, left=10pt, right=10pt, top=8pt, bottom=8pt,
  beforeafter skip balanced=6pt,
  before upper={\textcolor{examplefg}{\sffamily\bfseries #1:}\ }}
\newcommand{\muted}[1]{\begingroup\color{.!55}#1\endgroup}

\newcommand{\incolor}[2]{\begingroup\color{#1}#2\endgroup}

\definecolor{Pcol}{RGB}{0,94,160}   
\definecolor{Ucol}{RGB}{0,122,90}   
\definecolor{Fcol}{RGB}{190,75,0}   
\newcommand{\cP}[1]{\incolor{Pcol}{#1}}
\newcommand{\cU}[1]{\incolor{Ucol}{#1}}
\newcommand{\cF}[1]{\incolor{Fcol}{#1}}

\usepackage{tikz}
\usetikzlibrary{arrows.meta,positioning,calc,decorations.pathmorphing,shapes.geometric,shadows}

\newcommand{\ours}{NCA-CO}
\newcommand{\Hrel}{\widehat H}
\newcommand{\E}{\mathbb{E}}
\newcommand{\Cut}{\mathrm{Cut}}
\newcommand{\pfire}{p_{\mathrm{fire}}}

\newcommand{\nb}{\partial}
\newcommand{\mset}[1]{\{\!\{#1\}\!\}}
\newcommand{\cin}{\mathrm{in}}
\newcommand{\cout}{\mathrm{out}}
\newcommand{\chid}{\mathrm{hid}}
\DeclareMathOperator{\sign}{sign}
\DeclareMathOperator{\Bern}{Bernoulli}

\DeclareMathOperator*{\argmax}{arg\,max}

\renewcommand{\algorithmiccomment}[1]{\hfill{\color{black!55}\footnotesize$\triangleright$~#1}}

\newcommand{\cycedge}[4]{\ifnum#3=#4\relax
  \draw[black!35, densely dotted, line width=0.7pt] (#1) -- (#2);\else
  \draw[Ucol, line width=1.4pt] (#1) -- (#2);\fi}
\newcommand{\cycspin}[2]{\ifnum#2=1\relax
  \fill[black!85] (#1) circle (2.4pt);\else
  \filldraw[fill=white, draw=black!85, line width=0.7pt] (#1) circle (2.4pt);\fi}
\newcommand{\fourcyc}[5]{%
  \begin{scope}[shift={(#1,0)}]
    \coordinate (v1) at (0,0.55); \coordinate (v2) at (0.55,0.55);
    \coordinate (v3) at (0.55,0);  \coordinate (v4) at (0,0);
    \cycedge{v1}{v2}{#2}{#3}\cycedge{v2}{v3}{#3}{#4}
    \cycedge{v3}{v4}{#4}{#5}\cycedge{v4}{v1}{#5}{#2}
    \cycspin{v1}{#2}\cycspin{v2}{#3}\cycspin{v3}{#4}\cycspin{v4}{#5}
  \end{scope}}

\usepackage[textsize=tiny]{todonotes}
\usepackage{enumitem}
\definecolor{fastc}{HTML}{0072B2}
\definecolor{medc}{HTML}{D55E00}
\definecolor{slowc}{HTML}{009E73}

\icmltitlerunning{Neural Cellular Automata for Combinatorial Optimization}

\begin{document}
\raggedbottom
\twocolumn[
\icmltitle{Neural Cellular Automata for Combinatorial Optimization}



\icmlsetsymbol{equal}{*}

\begin{icmlauthorlist}
\icmlauthor{Idriss Malek}{yyy}
\icmlauthor{Abdessalam Ed-dib}{yyy}

\end{icmlauthorlist}

\icmlaffiliation{yyy}{ Electrical and Computer Engineering,
New York University, Tandon School of Engineering, New York, USA}

\icmlcorrespondingauthor{Idriss Malek}{im2868@nyu.edu}

\icmlkeywords{Machine Learning, ICML}

\vskip 0.3in
]



\printAffiliationsAndNotice{} 

\begin{abstract}
Popular heuristics for solving combinatorial optimization problems on graphs, such as greedy descent, simulated annealing, and Langevin-based samplers, often rely on local search and sampling methods. These methods use hand-designed rules to explore the space of feasible solutions. In contrast, neural solvers learn a distribution over the space of feasible solutions, with the goal of assigning more mass to low-energy samples. However, they do not consistently outperform strong sampling methods and can show a significant decrease in performance on unfamiliar graph families. In this work, we investigate whether a learned neural local rule can compete with both traditional heuristics and neural solvers while also transferring to unseen graph families. We introduce \textbf{Neural Cellular Automata for Combinatorial Optimization}\footnote{Code and pretrained models:
\url{https://github.com/Idriss-Malek/NCACO}.} (\ours{}), in which each variable updates its state based on its neighbors’ states using a small neural network shared across the graph. To train this neural rule without labels, we optimize the expected objective value at the end of a multi-step rollout, allowing worsening moves that contribute to a lower final energy. Across seven benchmarks, \ours{} achieves the best or joint-best result in 20 of 21 time-matched comparisons with the baselines. The learned rule also transfers better to unseen graph families than other neural solvers.
 
\end{abstract}
\begin{figure*}[t]
    \centering
    \begin{tikzpicture}[
  font=\scriptsize,
  tile/.style={rounded corners=4pt, draw=black!18, fill=black!2.5, line width=0.6pt},
  ttl/.style={font=\sffamily\bfseries\scriptsize, text=takeawayfg, anchor=base west, inner sep=0pt},
  tinyt/.style={font=\tiny, text=black!65, inner sep=1pt},
  arr/.style={-{Stealth[length=4pt,width=3.5pt]}, line width=0.7pt, black!70},
  cutedge/.style={line width=0.9pt, black!75},
  uncutedge/.style={line width=0.6pt, black!30, densely dotted},
  spin0/.style={fill=black!85, draw=white, line width=0.4pt},
  spin1/.style={fill=spinpos, draw=white, line width=0.4pt},
  spin2/.style={fill=black!12, draw=black!45, line width=0.5pt},
  spin3/.style={fill=spinpos!40, draw=white, line width=0.4pt},
  spin4/.style={fill=black!35, draw=white, line width=0.4pt},
  gbox/.style={rounded corners=3pt, draw=black!45, line width=0.6pt, fill=white, align=center, inner sep=3pt},
]
\draw[tile] (0,0) rectangle (17,-3.35);
\node[ttl] at (0.25,-0.4) {(a) One step};
\begin{scope}[shift={(0.45,-2.5)}] \Graph{\GE}{0,0,1,0,0,1,1,1}{-1}{2.9pt} \end{scope}
\node at (1.37,-2.98) {$x^{(t)}$, cut $6$};
\draw[arr, Fcol] (2.5,-1.9) -- node[above, font=\scriptsize, text=Fcol] {fire} node[below, tinyt, text=Fcol] {$m_i\!\sim\!\mathrm{Bern}(p_{\mathrm{fire}})$} (4.05,-1.9);
\begin{scope}[shift={(4.2,-2.5)}] \Graph{\GE}{0,0,1,0,0,1,1,1}{0,5,7}{2.9pt} \end{scope}
\node at (5.12,-2.98) {firing cells $m_i=1$};
\node[gbox, draw=Ucol, fill=Ucol!6, text=Ucol, font=\small] (f) at (7.55,-1.9) {$f_\theta$};
\draw[arr] (6.2,-1.9) -- (f.west);
\draw[arr] (f.east) -- (9.2,-1.9);
\coordinate (ci) at (7.55,-1.18);
\foreach \p/\s in {(6.85,-0.8)/0, (6.8,-1.42)/1, (8.25,-0.8)/1, (8.3,-1.42)/0} {
  \draw[-{Stealth[length=3pt,width=2.6pt]}, Pcol, line width=0.6pt, shorten >=4.2pt, shorten <=3pt] \p -- (ci);
  \path[spin\s] \p circle [radius=2.6pt];}
\path[spin1] (ci) circle [radius=2.6pt];
\draw[Fcol, line width=1pt] (ci) circle [radius=4.2pt];
\node[tinyt, text=Pcol, anchor=south] at (7.55,-0.72) {perceive the neighbors $j\in\partial i$};
\draw[arr, Ucol, line width=0.6pt, shorten <=4.5pt] (ci) -- (f.north);
\node[tinyt, anchor=north] at (7.55,-2.18) {same rule at every cell};
\begin{scope}[shift={(9.35,-2.5)}] \Graph{\GE}{1,0,1,0,0,0,1,0}{-1}{2.9pt} \end{scope}
\node at (10.27,-2.98) {$x^{(t+1)}$, cut $9$};
\node[anchor=north] at (14.35,-0.55) {$x_i^{(t+1)}=\Pi\bigl(x_i^{(t)}+\textcolor{Fcol}{m_i}\,\textcolor{Ucol}{f_\theta}(\textcolor{Pcol}{z_i})\bigr)$};
\node[tinyt, anchor=north] at (14.35,-1.0) {$\textcolor{Pcol}{z_i}$: the states of $i$ and of its neighbors};
\begin{scope}[shift={(11.95,-1.75)}]
  \path[spin1] (0,0) circle [radius=2.9pt]; \node[anchor=west] at (0.15,0) {$s_i=+1$};
  \path[spin0] (0,-0.45) circle [radius=2.9pt]; \node[anchor=west] at (0.15,-0.45) {$s_i=-1$};
  \path[spin1] (0,-0.9) circle [radius=2.9pt]; \draw[Fcol, line width=1.1pt] (0,-0.9) circle [radius=4.6pt];
  \node[anchor=west] at (0.15,-0.9) {fires at step $t$};
  \draw[cutedge] (2.55,0) -- (3.05,0); \node[anchor=west] at (3.1,0) {cut edge};
  \draw[uncutedge] (2.55,-0.45) -- (3.05,-0.45); \node[anchor=west] at (3.1,-0.45) {uncut edge};
  \node[anchor=west, tinyt] at (2.5,-0.9) {cut = number of cut edges};
\end{scope}
\draw[tile] (0,-3.55) rectangle (17,-6.5);
\node[ttl] at (0.25,-3.95) {(b) A rollout: $D$ steps of $f_\theta$ from a random state; the output is the best assignment visited};
\foreach \k/\t/\s/\c in {0/0/{1,1,1,0,0,0,0,0}/5, 1/32/{1,1,1,0,0,1,0,0}/7, 2/64/{1,1,1,0,1,0,1,0}/8, 3/128/{1,0,1,1,1,1,1,0}/7,
                         4/256/{1,0,1,1,1,0,1,0}/9, 5/512/{1,0,1,1,1,0,0,0}/9, 6/1024/{1,0,1,0,1,1,1,0}/10} {
  \pgfmathsetmacro\xo{0.55+2.35*\k}
  \begin{scope}[shift={(\xo,-5.65)}, scale=0.78] \Graph{\GE}{\s}{-1}{2.4pt} \end{scope}
  \node at (\xo+0.72,-4.35) {$t=\t$};
  \node at (\xo+0.72,-6.08) {cut $\c$};
  \ifnum\k<6 \draw[arr, Ucol] (\xo+1.6,-5.2) -- node[above, tinyt, text=Ucol] {$f_\theta$} (\xo+2.25,-5.2); \fi
}
\draw[summaryfg, line width=0.9pt, rounded corners=3pt] (14.62,-5.85) rectangle (16.15,-4.52);
\node[star, star points=5, star point ratio=2.3, fill=summaryfg, inner sep=0pt, minimum size=8pt] at (16.15,-4.52) {};
\node[font=\scriptsize\bfseries, text=summaryfg] at (16.6,-6.08) {best};
\node[tinyt] at (7.6+0.72,-6.3) {a step may lower the cut};
\draw[tile] (0,-6.7) rectangle (17,-10.6);
\node[ttl] at (0.25,-7.1) {(c) Training from a persistent pool};
\node[font=\scriptsize] at (1.3,-7.5) {pool $\mathcal B$};
\foreach \d in {2,1} {\draw[black!45, fill=white, line width=0.5pt, rounded corners=2pt] (0.55+0.1*\d,-9.0+0.1*\d) rectangle (1.95+0.1*\d,-7.85+0.1*\d);}
\draw[black!45, fill=white, line width=0.5pt, rounded corners=2pt] (0.55,-9.0) rectangle (1.95,-7.85);
\begin{scope}[shift={(0.76,-8.8)}, scale=0.55] \Graph{\GE}{1,1,1,0,1,0,1,0}{-1}{1.9pt} \end{scope}
\node[tinyt] at (1.3,-9.25) {(instance, state)};
\draw[black!45, densely dashed, rounded corners=3pt, line width=0.6pt] (2.9,-7.35) rectangle (8.1,-9.95);
\node[font=\scriptsize\bfseries] at (5.5,-7.55) {perturb};
\draw[arr] (2.25,-8.4) -- node[above, tinyt] {draw $B$} (2.9,-8.4);
\begin{scope}[shift={(3.2,-8.8)}, scale=0.55] \Graph{\GE}{1,3,1,4,1,0,3,0}{-1}{1.9pt} \end{scope}
\begin{scope}[shift={(5.0,-8.8)}, scale=0.55]
  \draw[black!55, densely dashed, line width=0.5pt] (0.5,0.25) ellipse [x radius=0.75, y radius=0.6];
  \Graph{\GE}{1,1,1,2,1,2,2,0}{-1}{1.9pt}
\end{scope}
\begin{scope}[shift={(6.8,-8.8)}, scale=0.55]
  \foreach \i/\x/\y in \GV {\coordinate (g\i) at (\x,\y);}
  \foreach \a/\b in {0/1,5/6} {\draw[Fcol!70, line width=0.6pt, densely dashed] (g\a) -- (g\b);
    \node[text=Fcol, font=\tiny, inner sep=0pt] at ($(g\a)!0.5!(g\b)$) {$\times$};}
  \foreach \a/\b in {0/5,1/6} {\draw[takeawayfg!30, line width=2.4pt] (g\a) -- (g\b);}
  \Graph{{1/2,0/3,1/3,1/4,2/4,3/4,3/5,3/6,4/6,4/7,2/7,6/7,0/5,1/6}}{1,1,1,0,1,0,1,0}{-1}{1.9pt}
\end{scope}
\foreach \x/\a/\b in {3.7/temperature/{$x\leftarrow\Pi(x+\sigma\zeta)$}, 5.5/destroy/{reset some cells}, 7.3/reoptimize/{rewire $G\to G'$,\\keep $x$}} {
  \node at (\x,-9.2) {\a};
  \node[tinyt, align=center, anchor=north] at (\x,-9.36) {\b};}
\draw[black!45, rounded corners=3pt, line width=0.6pt, fill=white] (8.6,-7.35) rectangle (12.75,-9.95);
\node[font=\scriptsize\bfseries] at (10.67,-7.55) {unroll};
\draw[arr] (8.1,-8.4) -- (8.6,-8.4);
\begin{scope}[shift={(8.9,-8.8)}, scale=0.55] \Graph{\GE}{1,1,1,2,1,2,2,0}{-1}{1.9pt} \end{scope}
\begin{scope}[shift={(11.5,-8.8)}, scale=0.55] \Graph{\GE}{1,0,1,0,1,1,1,0}{-1}{1.9pt} \end{scope}
\draw[arr, Ucol] (10.0,-8.4) -- node[above, tinyt, text=Ucol] {$N$ steps of (a)} (11.4,-8.4);
\node at (9.43,-9.2) {$x^{(0)}$}; \node at (12.03,-9.2) {$x^{(N)}$};
\node[gbox, text width=3.0cm] (L) at (15.0,-8.4) {\textbf{loss}: relaxed energy of the final readout\\[2pt] $\widehat H_G\bigl(p(x^{(N)})\bigr)/Z_G$};
\draw[arr] (12.75,-8.4) -- (L.west);
\draw[arr, black!55, densely dashed] (L.north) -- (L.north |- 0,-7.12) -- node[above, tinyt] {backpropagate through the $N$ steps, update $\theta$} (12.2,-7.12) -- (12.2,-7.35);
\draw[arr, black!55] (10.67,-9.95) -- (10.67,-10.2) -- node[below, tinyt] {write the final states back (detached)} (1.3,-10.2) -- (1.3,-9.42);
\end{tikzpicture}
    \caption{Illustration of \ours{}: (a) One step applying the learned local rule. (b) Succession of steps leads to the best solution. (c) BPTT training with persistent pool.}
    \label{fig:main_fig}
\end{figure*}
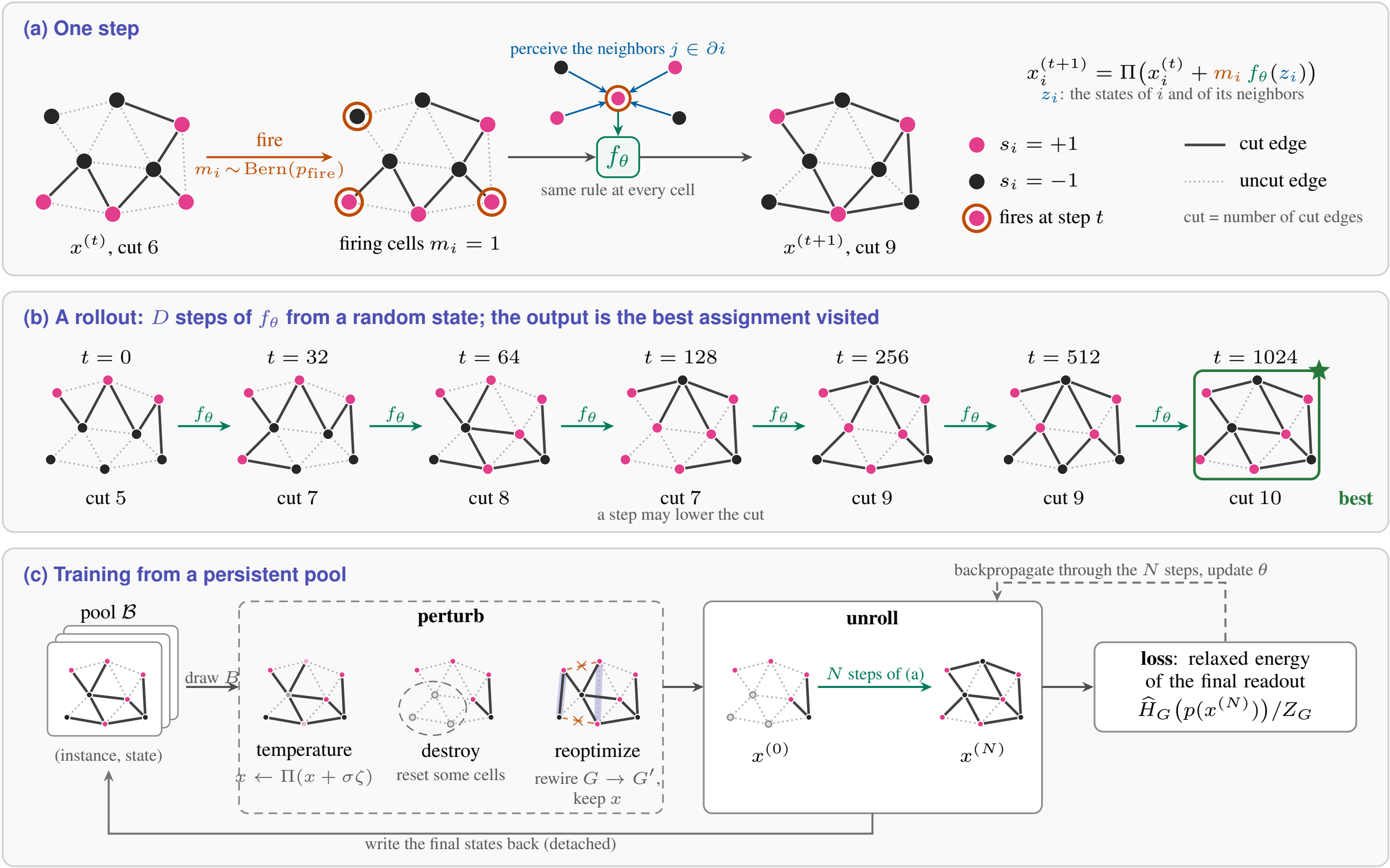

\section{Introduction}

To solve combinatorial optimization problems, we often rely on local search heuristics that perform a sequence of small changes~\citep{hoos2004stochastic}. Although they share the same high-level recipe, heuristics differ in how they define the update rule: greedy descent always improves the objective, while simulated annealing allows worsening moves with a certain probability to escape local optima~\citep{kirkpatrick1983optimization}. More recent samplers such as iSCO and RLSA improve this recipe using the gradients of the objective function to guide which moves they propose~\citep{sun2023revisiting,feng2025regularized}. Yet, in all of these approaches, the rule is designed by hand.

More recently, a new class of solvers that rely on neural networks has emerged. These solvers learn to construct solutions through iterative denoising, by guiding local search, or by following a neural policy~\citep{khalil2017learning,barrett2020exploratory,sun2023difusco,sanokowski2024diffusion,sanokowski2025scalable}. Yet strong sampling methods can still outperform these learned solvers~\citep{sun2023revisiting,feng2025regularized}, and their performance can deteriorate when they are used on out-of-distribution graph families. In this work, we explore the intersection of these two streams of research: can we learn a neural local rule that outperforms both other neural solvers and hand-designed heuristics? And can it maintain strong performance on unseen graphs at test time?

Neural cellular automata (NCAs) offer a natural way to test this idea~\citep{mordvintsev2020growing}. We introduce \ours{}, an NCA in which the variables of the optimization problem are the cells that sit on the nodes of the instance graph (\cref{fig:main_fig}). At each step, a cell uses its neighbors' states to update its own state, following the output of a small neural network. As in traditional heuristics, the learned rule is shared across all cells. We train the network in an unsupervised manner by running it for $N$ steps and minimizing the relaxed energy of the final assignment. This objective allows the learned rule to take moves whose benefit emerges only after subsequent updates.

\paragraph{Contributions.}
Our contributions are threefold.
\begin{itemize}[leftmargin=1.5em, itemsep=2pt]
\item \hyperref[sec:method]{\textbf{A formulation of local search.}}
    To place both classical heuristics and our learned rule within the same general framework (\cref{tab:levels}), we express local search methods in terms of \cP{perception} (what each variable sees), \cU{update} (how each variable is changed), and \cF{firing} (when each variable can be changed).

\item \hyperref[sec:level3]{\textbf{\ours{}}}.
    Based on this formulation, we develop \ours{}, a neural cellular automaton trained to solve combinatorial optimization problems. We further provide several implementation tricks to enable fast inference at test time (\cref{sec:level4}).

\item \hyperref[sec:experiments]{\textbf{Solution quality and transfer.}}
    We test \ours{} on seven benchmarks (including maximum cut, minimum dominating set, maximum independent set, and maximum clique) and compare it with several baselines. We find that \ours{} matches or outperforms the baselines in 20 of 21 time-matched comparisons (\cref{tab:maxcut,tab:mis}). We also find that \ours{} transfers to unseen graph families better than the other neural baselines. On out-of-distribution MaxCut graphs where the diffusion solvers' gaps reach $5$--$8\%$, the gap for \ours{} stays below $0.5\%$ (\cref{tab:ood-maxcut}).
\end{itemize}
Our code, pretrained models, and dataset generation scripts
are available at
\url{https://github.com/Idriss-Malek/NCACO}.
\section{Related Work}
\label{sec:related}
Our approach sits at the intersection of local search heuristics, neural solvers for combinatorial optimization, and cellular automata that apply a shared rule to produce emergent complex behaviors.

\textbf{Classical solvers for graph optimization.}
We study four NP-hard graph problems: maximum cut (MaxCut), minimum dominating set (MDS), maximum independent set (MIS), and maximum clique (MaxCl)~\citep{karp1972reducibility,GJ79}. To solve these problems, some classical approaches rely on problem-specific solutions, such as semidefinite relaxation for MaxCut~\citep{goemans1995improved} and reduction-based search for MIS~\citep{lamm2017finding,hespe2019scalable}. General-purpose integer programming solvers such as Gurobi~\citep{gurobi} and CPLEX~\citep{cplex} have also gained widespread adoption. A third family of approaches that is closer to \ours{} consists of methods that iteratively modify a candidate assignment. For example, simulated annealing improves upon greedy descent by allowing worsening moves with a certain temperature-dependent probability~\citep{kirkpatrick1983optimization}. More recently, iSCO and RLSA use gradients of the objective function to propose moves~\citep{sun2023revisiting,feng2025regularized}. These modern samplers provide strong hand-designed baselines that compete with and sometimes outperform neural solvers.\\
\textbf{Learning to search on graphs.}
Neural solvers differ in how they learn to generate good solutions~\citep{bengio2021machine,cappart2023combinatorial}. S2V-DQN learns to construct a solution one decision at a time~\citep{khalil2017learning}, whereas ECO-DQN can revisit earlier decisions~\citep{barrett2020exploratory}. Other approaches use graph neural networks to guide tree search~\citep{li2018combinatorial} or train directly on a relaxation of the combinatorial objective~\citep{karalias2020erdos,schuetz2022combinatorial}. LTFT~\citep{zhang2023let} uses Generative Flow Networks~\cite{bengio2023gflownet} to produce solutions sequentially. Many diffusion-based solvers have also been proposed. Among them, DIFUSCO is a supervised learning method that learns from solver-generated solutions~\citep{sun2023difusco}, while DiffUCO and SDDS are unsupervised and train without solution labels~\citep{sanokowski2024diffusion,sanokowski2025scalable}. RLNN incorporates the regularized Langevin dynamics used in RLSA into a learned solver~\citep{feng2025regularized}, but underperforms its heuristic counterpart according to the original paper. DiffUCO and SDDS are particularly relevant to our evaluation because they, too, learn an iterative solver without labels. For a fair comparison, we compare their performance with that of \ours{} under the same inference time budget.

\textbf{Cellular automata and learned local rules.}
Cellular automata apply a shared update rule to the neighborhood of each cell~\citep{vonneumann1966theory,wolfram1983statistical,kari2005theory}. Prior work has used such rules directly for graph optimization, including coloring~\citep{akbaritorkestani2011cellular}, Ising ground states~\citep{handa2019finding}, and independent sets~\citep{dellanna2025maximum}. Neural cellular automata learn the shared rule~\citep{mordvintsev2020growing}, and graph NCAs extend this construction to irregular neighborhoods~\citep{grattarola2021learning}. Closely related work learns local updates for pathfinding~\citep{earle2023pathfinding}, uses recurrent message passing for constraint satisfaction~\citep{toenshoff2021graph,tonshoff2022one}, and learns to maintain independent sets as a graph changes~\citep{parkar2025unsupervised}. In \ours{}, the graph specifies which variables exchange information, and the relaxed objective after a rollout supplies the training signal for their shared update rule. We study how well this rule searches on a fixed instance and how well it transfers to other graph families.
\section{Problem Setting}
\label{sec:setting}

\textbf{Problems on graphs.}
Each problem is defined on an undirected graph $G=(V,E)$ with vertex set $V$, edge set $E$, and $n=|V|$ vertices. Each vertex $i$ carries a variable $s_i$: for MaxCut, $s_i\in\{-1,+1\}$ specifies a side of the cut, and for the set problems, $s_i\in\{0,1\}$ indicates whether vertex $i$ is selected. We write $s=(s_i)_{i\in V}$ for the full assignment, $\nb i$ for the neighbors of $i$, and $s_{\nb i}$ for their values. The objective is to minimize an energy
\begin{equation}
    H(s)=\sum_{i\in V}\psi_i\bigl(s_i,s_{\nb i}\bigr),
    \label{eq:energy}
\end{equation}
where each term depends only on a vertex and its neighbors. These same neighborhoods determine how \ours{} operates: each vertex is a cell that reads the states of its neighbors.

\textbf{Running example: MaxCut.}
MaxCut divides the vertices into two groups to maximize the total weight of the edges between them. A spin $s_i\in\{-1,+1\}$ records which group contains vertex $i$. For an edge $(i,j)$ of weight $w_{ij}$, the product $s_i s_j$ is $+1$ if its endpoints are in the same group and $-1$ if they are in different groups. The Ising energy $H(s)$ therefore adds the weights of edges within groups and subtracts the weights of edges crossing the cut. If $W=\sum_{(i,j)\in E}w_{ij}$ is the total edge weight, then
\begin{equation}
    H(s)=\sum_{(i,j)\in E}w_{ij}s_i s_j
        =W-2\Cut(s),
    \label{eq:ising}
\end{equation}
so minimizing $H$ maximizes the cut.

Moving vertex $i$ to the other group flips its spin from $s_i$ to $-s_i$. Only the edges incident to $i$ change their contribution to the energy. To compute that change, we define the \cP{local field} at $i$ as the weighted sum of its neighbors' spins,
\begin{equation}
    \cP{h_i(s)}:=\sum_{j\in\nb i}w_{ij}s_j.
    \label{eq:field}
\end{equation}
The incident edges contribute $s_i\,\cP{h_i(s)}$ before the flip and $-s_i\,\cP{h_i(s)}$ afterward. The energy change is therefore $\Delta_i H(s)=-2s_i\,\cP{h_i(s)}$, which vertex $i$ can compute from its own spin and its local field.

\paragraph{Product distributions.}
So far, we have evaluated the energy $H(s)$ for a fixed assignment $s$. For training, we let each vertex $i$ carry a distribution $p_i$ over its possible values. Drawing one value independently at each vertex gives a random assignment $s$ with product distribution $p=p_1\otimes\cdots\otimes p_n$. Its expected energy defines the relaxed energy
\begin{equation}
    \Hrel(p):=\E_{s\sim p}[H(s)]
    =\sum_{i\in V}\E_{s\sim p}\bigl[\psi_i(s_i,s_{\nb i})\bigr].
    \label{eq:relaxed}
\end{equation}
When each $p_i$ puts all its mass on a single value $s_i$, this expression recovers the energy of the corresponding assignment.

For MaxCut, let $\mu_i:=\E[s_i]=p_i(+1)-p_i(-1)$ be the mean spin at vertex $i$. Since the spins are independent, $\E[s_i s_j]=\mu_i\mu_j$ on each edge. Taking the expectation in \cref{eq:ising} therefore gives
\begin{equation}
    \Hrel(p)=\sum_{(i,j)\in E}w_{ij}\,\mu_i\mu_j.
    \label{eq:relaxed-ising}
\end{equation}
More generally, if we fix all distributions except $p_i$, the expected energy is a weighted average over the possible values of $s_i$, with weights given by $p_i$. Thus $\Hrel$ is affine in each $p_i$ separately, a property known as \emph{multiaffinity}.

\section{Method}
\label{sec:method}

\begin{figure}[!htbp]
    \centering
    \includegraphics[width=0.48\columnwidth]{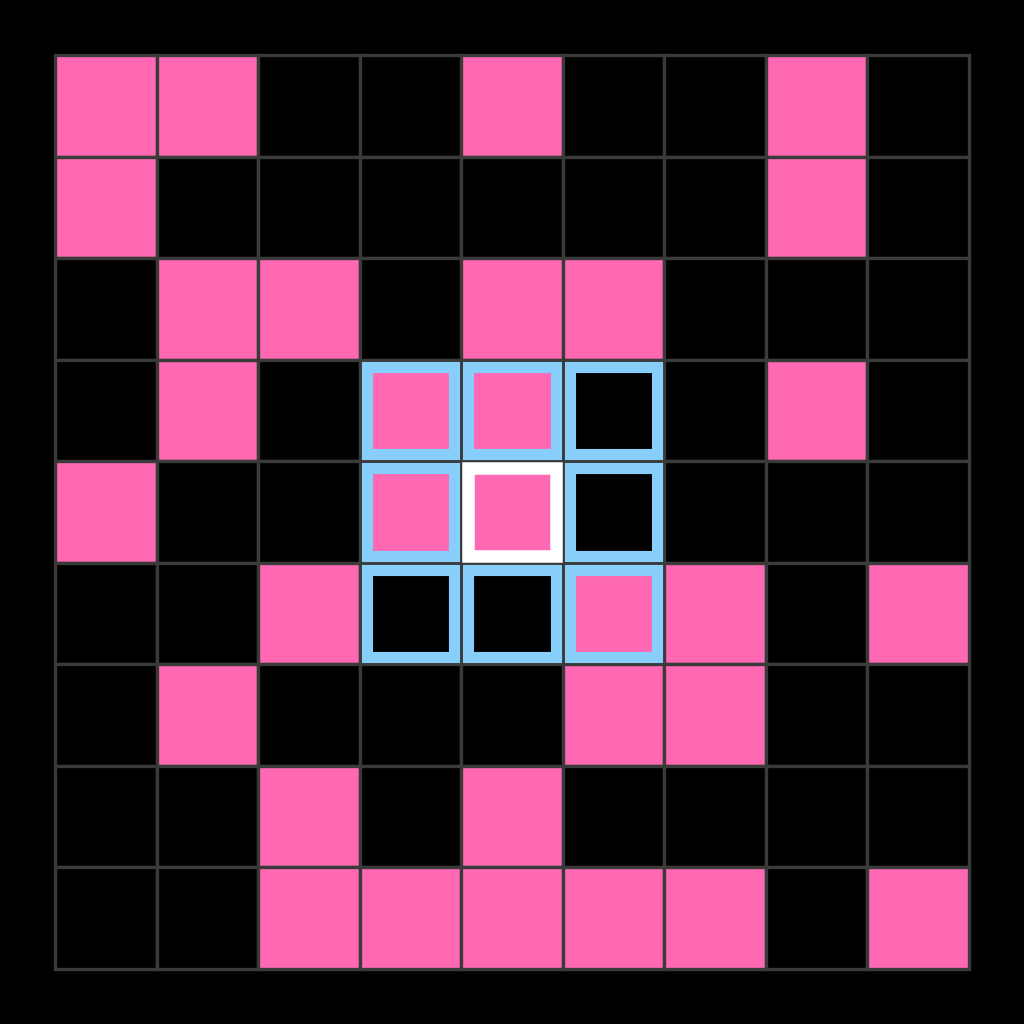}
    \hfill
    \includegraphics[width=0.48\columnwidth]{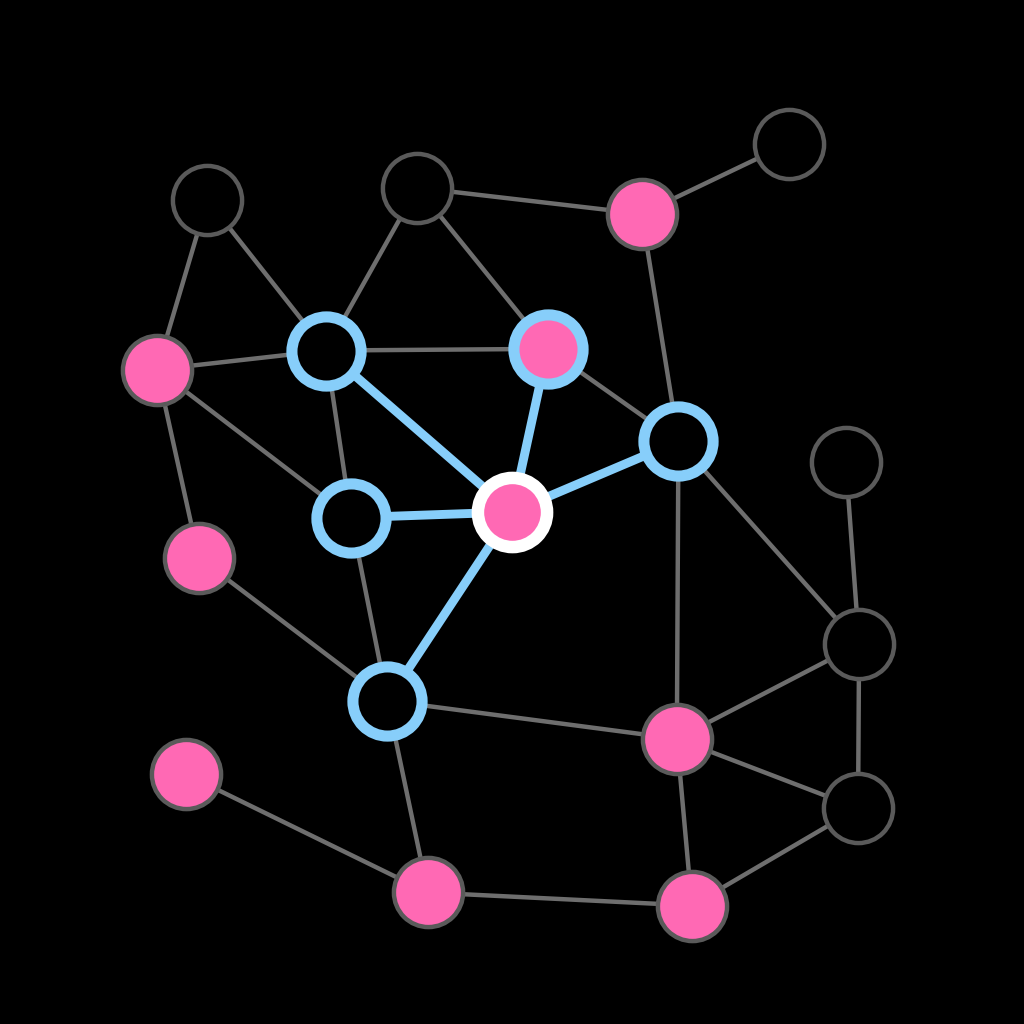}
    \caption{Neighborhoods on a grid (left) and on a graph (right). In each panel, the neighbors of the white cell are shown in light blue.}
    \label{fig:comparison}
\end{figure}

\ours{} runs a cellular automaton on the graph that defines the optimization problem. Each vertex is a cell, and the edges determine which cells are neighbors (\cref{fig:comparison}). All cells use the same learned rule to update their states from local information. Training this rule on the energy reached after several steps ties the local updates to the objective of the whole graph.

\paragraph{Local update rules.}
To describe classical heuristics and \ours{} in the same terms, we distinguish what a cell observes, how it proposes a change, and when it applies that change. Following the terminology of \citet{etcheverry2026reasoning}, we call these components \cP{perception}, \cU{update}, and \cF{firing}.

Let $x_i^{(t)}$ denote the state of cell $i$ at step $t$. The cell first computes its \cP{perception} $z_i^{(t)}$ by aggregating its neighbors' states together with the attributes $e_{ij}$ of the edges connecting them. For example, in MaxCut this aggregation can be the weighted sum of neighboring spins, which gives the local field in \cref{eq:field}. Given this perception and its own state, the cell proposes a change. One step takes the form
\begin{equation}
\begin{aligned}
    \cP{z_i^{(t)}}
    &= \cP{\mathcal Z}\!\left(
        \mset{(x_j^{(t)},e_{ij}):j\in\nb i}
    \right),\\
    x_i^{(t+1)}
    &= \Pi\!\left(
        x_i^{(t)}
        + \cF{m_i^{(t)}}\,
          \cU{f_t}\!\left(x_i^{(t)},\cP{z_i^{(t)}},\xi_i^{(t)}\right)
    \right).
\end{aligned}
\label{eq:template}
\end{equation}
The \cU{update} $f_t$ specifies the proposed change to the state of vertex $i$, such as a spin flip in MaxCut. The \cF{firing mask} $m_i^{(t)}\in\{0,1\}$ determines whether cell $i$ applies the change at that step. Finally, $\Pi$ maps the resulting state back to the admissible set when needed.

This template captures many local search methods, including greedy 1-flip descent and simulated annealing. We show how each method fits the template by identifying what each vertex observes, how it updates its state, and when it fires. This comparison motivates \ours{}, which learns the perception and update rules.
\begin{table*}[t]
\centering\footnotesize
\setlength{\tabcolsep}{3.6pt}
\caption{Local dynamics as (\cP{perception}, \cU{update}, \cF{firing}) triples of template~\eqref{eq:template}.}
\label{tab:levels}
\begin{tabular}{@{}cllllll@{}}
\toprule
Level & Method & Memory per variable & \cP{Perception $z_i$} & \cU{Update} & \cF{Firing}\\
\midrule
1 & Greedy descent & none & local field $h_i$ & $s_i\leftarrow-\sign h_i$ & one at a time\\
2 & Simulated annealing & none (global $T_t$) & local field $h_i$ & Metropolis move at $T_t$ & one at a time\\
2 & Hopfield--Tank network & analog potential & weighted activations & gradient-flow step & all, continuous time\\
2 & Simulated bifurcation & amplitude, momentum & weighted amplitudes & symplectic step, annealed & all, synchronous\\
\rowcolor{takeawaybg}
3 & \textbf{\ours{} (ours)} & $C_{\chid}$ learned channels & learned heads, \eqref{eq:perception} & learned MLP $f_\theta$, \eqref{eq:update} & random, $\Bern(\pfire)$\\
\bottomrule
\end{tabular}
\end{table*}

\subsection{Where greedy descent stops?}
\label{sec:level1}

For MaxCut, greedy 1-flip descent updates one spin at a time. In the notation of \eqref{eq:template}, cell $i$ stores its spin $x_i=s_i$ and perceives the \cP{local field $z_i=h_i(s)$}. Its \cU{update} chooses the spin that minimizes $s_i h_i(s)$: it sets $s_i\leftarrow-\sign(h_i(s))$ when the field is nonzero and keeps the current spin on a tie. The \cF{firing mask} selects one cell at a time. This gives zero-temperature single-spin dynamics with ties kept~\citep{glauber1963time}, equivalently a sequential Hopfield update with couplings $-w_{ij}$~\citep{hopfield1982neural}.

Every accepted flip strictly decreases the energy. Once no spin can improve the cut by flipping, the search has reached a \emph{1-flip optimum}. At such an assignment, each vertex has at least as much incident weight across the cut as on its own side. Summing over vertices gives $\Cut(s)\geq W/2$ for nonnegative weights, but a better cut may require changing several spins.

Does relaxing the spins remove this obstacle? For MaxCut, the relaxed energy in \eqref{eq:relaxed-ising} is affine in each mean spin $\mu_i$ when the others are fixed. Moving $\mu_i$ partway from $s_i$ toward $-s_i$ therefore changes the energy by the same fraction of the full flip cost $\Delta_i H(s)$. If the flip cannot improve the cut, neither can a partial move along that coordinate.

\begin{takeaway}[Takeaway]
At a 1-flip optimum, allowing a spin to change continuously still gives greedy descent no improving single-variable move. Escaping requires a rule that can accept a non-improving move or coordinate changes across variables.
\end{takeaway}
\subsection{Escapes designed by hand}
\label{sec:level2}

Classical solvers keep the \cP{perception} of greedy descent, the local field, and escape by redesigning the other slots. Simulated annealing~\citep{kirkpatrick1983optimization} redesigns the \cU{update}: it replaces the greedy move by a Metropolis move, accepted with probability $\min\{1,e^{-\Delta_iH/T_t}\}$ under a decreasing temperature $T_t$, so that uphill moves are frequent early and rare late. Hopfield--Tank networks~\citep{hopfield1985neural} and simulated bifurcation~\citep{goto2019combinatorial,goto2021high} escape deterministically instead. They give each variable a \emph{memory}, an analog potential or an amplitude with a momentum; they update all variables together; and they anneal a gain or a bifurcation parameter. Tabu and breakout local search~\citep{glover1989tabu,benlic2013breakout} also keep a memory per variable, a tabu memory, but choose each move by a global $\argmax$, which places them outside template~\eqref{eq:template}. \Cref{tab:levels} lists the local methods as (\cP{perception}, \cU{update}, \cF{firing}) triples.

\textbf{Firing matters.}
Choosing how to \cF{fire} is crucial to the quality of solutions found. If every variable applies the greedy update at once, a symmetric threshold network can fall into a cycle of period two. If variables fire one at a time, it always reaches a 1-flip optimal solution at best~\citep{goles1985decreasing,bruck1990convergence}. Random asynchronous firing, in which each variable fires independently with probability $\pfire$ can be used as a trade-off between these two choices.

\begin{examplebox}
\begin{center}
\begin{tikzpicture}
  \fourcyc{0}{1}{1}{1}{1}
  \draw[{Stealth[length=3pt]}-{Stealth[length=3pt]}, black!60, line width=0.6pt] (0.72,0.275) -- (1.23,0.275);
  \fourcyc{1.4}{0}{0}{0}{0}
  \fourcyc{3.0}{0}{0}{1}{1}
  \fourcyc{4.6}{1}{0}{1}{0}
  \node[font=\scriptsize] at (0.97,-0.3) {(a) synchronous};
  \node[font=\scriptsize] at (3.275,-0.3) {(b) $\Cut=2$};
  \node[font=\scriptsize] at (4.875,-0.3) {(c) $\Cut=4$};
\end{tikzpicture}
\end{center}
\textbf{(a)} When all spins are $+$, each vertex would improve the cut
by flipping alone. Under synchronous firing, all four flip together,
so the spins alternate between all $+$ and all $-$.
\textbf{(b)} Each vertex has one neighbor on either side of the cut.
Flipping any one spin leaves the cut unchanged, so the greedy rule
keeps every spin in place at $\Cut=2$.
\textbf{(c)} Alternating spins cut all four edges, attaining the
maximum $\Cut=4$.
\end{examplebox}

\begin{takeaway}[Takeaway]
Classical methods use hand-designed rules to move beyond greedy descent. Some introduce randomness in \cU{how} variables update or in \cF{when} they fire. Others give each variable memory so that its past can influence its next update.
\end{takeaway}

\subsection{Training \ours{}}
\label{sec:level3}

\ours{} builds on the \hyperref[sec:level2]{local search methods discussed above} by learning the \cP{perception} and \cU{update} rules in template~\eqref{eq:template}. Each variable aggregates information from its neighbors and maintains $C_{\chid}$ memory channels. Variables fire independently at random. When a variable fires, its update combines its current state, the aggregated neighbor information, and a random input (\cref{fig:main_fig}).



\textbf{Cell state.}
Each variable $i$ is represented by a cell whose state $x_i$ comprises input, output, and hidden channels:
\begin{equation}
x_i = \bigl[x_i^{\cin};\, x_i^{\cout};\, x_i^{\chid}\bigr]
\in \mathbb{R}^{C},
\qquad
C = C_{\cin} + C_{\cout} + C_{\chid}.
\label{eq:state}
\end{equation}

The input channels $x_i^{\cin}=a_i$ store fixed, problem-specific features of variable $i$, such as its degree or label. The output channels represent its current value using $q$ fixed orthonormal tokens $o_1,\ldots,o_q\in\mathbb{R}^{C_{\cout}}$, one for each possible value. Orthonormality requires $C_{\cout}\ge q$. The hidden channels provide memory across updates. We initialize the output and hidden channels at random, so rollouts on the same instance can start from different states. For MaxCut, this allows a rollout to break the global spin-flip symmetry $s\mapsto -s$ without positional features.

\textbf{\cP{Perception} with edge-conditioned attention.} Each head assigns a weight to neighbor $j$ using the attributes $e_{ij}$ of the edge joining $i$ and $j$. These attributes encode the normalized edge weight and a degree term. The resulting attention weights are fixed throughout a rollout, while the neighbor states they weight evolve at each step. For each head $\ell\in[L]$, we compute
\begin{equation}
\begin{aligned}
\cP{\omega^\ell_{ij}}
    &= \cP{\phi_\ell(e_{ij})},\\
\cP{y_i^\ell}
    &= \cP{\rho_\ell\!\left(
        \mset{\omega^\ell_{ij}\,U_\ell x_j : j\in\nb i}
    \right)},\\
\cP{z_i}
    &= \cP{\bigl[x_i;\,y_i^1;\dots;y_i^L\bigr]}.
\end{aligned}
\label{eq:perception}
\end{equation}
Here $\phi_\ell$ is a small multilayer perceptron (MLP), $U_\ell\in\mathbb R^{d_y\times C}$ projects each neighbor's state, and $\rho_\ell$ aggregates the resulting vectors by sum, mean, or coordinate-wise maximum. We compute the edge weights once per instance and reuse them at every step, with one sparse aggregation per head. The choice of the aggregation functions influences the information extracted from the neighborhood. Sum heads preserve the magnitude needed to compute the local field, while mean and max heads offer complementary, degree-stable information.

For MaxCut, we also supply the normalized local field directly to the
update rule. Let $\mu_j=p_j(+1)-p_j(-1)$ denote the spin readout
in~\eqref{eq:readout}, and let $\tilde w_{ij}=w_{ij}/\bar w$. We append
two scalars to $z_i$:
\begin{equation}
    \cP{\tilde h_i
    = \frac{1}{|\nb i|}\sum_{j\in\nb i}\tilde w_{ij}\,\mu_j}
    \qquad\text{and}\qquad
    \cP{\mu_i\,\tilde h_i}.
\label{eq:field-input}
\end{equation}
The first is the degree-normalized field of the neighboring readouts.
The second indicates whether reversing the sign of $\mu_i$ would lower
the relaxed energy with all other readouts fixed. At a discrete
assignment, $\mu_i\tilde h_i>0$ means that flipping spin $i$ improves
the cut.

\textbf{\cU{Update} and \cF{firing}.}
At each step, a shared MLP $f_\theta$ uses each cell's perception to propose a
change to its output and hidden channels. Each cell fires independently
with probability $\pfire$ and applies the proposed change only if it fires:
\begin{equation}
\begin{aligned}
x_i^{\muted{(t+1)}}
    &= \Pi\!\left(
        x_i^{\muted{(t)}} +
        \cF{m_i^{\muted{(t)}}}\,
        \cU{f_\theta(z_i^{\muted{(t)}})}
    \right),\\
\cF{m_i^{\muted{(t)}}}
    &\overset{\mathrm{i.i.d.}}{\sim} \Bern(\pfire)
    \quad \text{over cells and steps}.
\end{aligned}
\label{eq:update}
\end{equation}
We parameterize the update using a gate for each mutable channel,
as in gated recurrent units~\citep{cho2014learning}. Let
$u_i^{(t)}=[x_i^{\cout,(t)};\,x_i^{\chid,(t)}]$ collect the output
and hidden channels. From $z_i^{(t)}$, the MLP produces a candidate
state $c_i^{(t)}$ and gate logits $g_i^{(t)}$. The proposed change is
\begin{equation}
\cU{f_\theta(z_i^{(t)})}
    = \bigl[0;\,
      \sigma(g_i^{(t)})\odot(c_i^{(t)}-u_i^{(t)})\bigr].
\label{eq:gated}
\end{equation}
The zero block keeps the input channels fixed. When the cell fires,
each gate determines how far its channel moves toward the candidate
before projection.

\textbf{Readout.}
Let $\mathcal V$ denote the set of admissible values, with
$q=|\mathcal V|$. Cell $i$ scores each value $v\in\mathcal V$ by
taking the inner product of its output channels with the token $o_v$.
A softmax with fixed temperature $\tau>0$ gives the readout distribution
\begin{equation}
p_i(v)
    = \frac{\exp(\langle x_i^{\cout},o_v\rangle/\tau)}
           {\sum_{u\in\mathcal V}\exp(\langle x_i^{\cout},o_u\rangle/\tau)},
    \qquad v\in\mathcal V.
\label{eq:readout}
\end{equation}
The decoded value is $\hat s_i\in\argmax_{v\in\mathcal V}p_i(v)$,
and its probability $\kappa_i=p_i(\hat s_i)$ gives the cell's confidence.

\textbf{Training objective.}
We train the rule to minimize the relaxed energy after $N$ update
steps. Scoring only the final state allows a rollout to pass through
higher-energy configurations without incurring an intermediate penalty. Let $p^{(N)}=p(x^{(N)})$ denote the readout~\eqref{eq:readout} after $N$ steps. We minimize the entropy-regularized objective
\begin{equation}
\mathcal L(\theta,\phi,U)
= \E\!\left[
    \frac{\Hrel_G(p^{(N)})}{Z_G}
    - T\sum_{i\in V(G)} \mathrm{H}(p_i^{(N)})
\right].
\label{eq:loss}
\end{equation}
The expectation is over the graph and initial state $(G,x^{(0)})\sim\mathcal B$ and the firing masks sampled during the rollout. For MaxCut, we set $Z_G=\sum_{(i,j)\in E}|w_{ij}|$, so the normalized energy lies in $[-1,1]$. The entropy term encourages each cell to spread probability across its possible values. Its coefficient $T$ can be annealed during training. We compute gradients through all $N$ steps using backpropagation through time (BPTT)~\citep{werbos1990backpropagation}.

\textbf{Persistent pool.}
The objective in~\eqref{eq:loss} scores the state after $N$ steps. If every rollout starts from a fresh initialization, the rule receives no training signal for how to continue the search beyond those steps. We therefore maintain a pool $\mathcal B$ of $M$ instance--state pairs. At each training iteration, we sample $B$ entries and replace $B_{\mathrm{fresh}}$ of them with new instances and initial states. We run all $B$ entries for $N$ steps and write the resulting pairs back to the pool (\cref{alg:train}).

When we sample a retained entry again, the search resumes from its previous state. An instance can thus accumulate more than $N$ updates while each training rollout remains $N$ steps long. Applying the same terminal loss from these later states encourages the rule to improve
poor solutions and preserve the quality of good ones. Reusing states across training iterations is analogous to persistent chains in energy-based models~\citep{tieleman2008training,du2019implicit} and to the sample pool used to train growing neural cellular automata~\citep{mordvintsev2020growing}.

\textbf{Perturbations.}
Before each $N$-step rollout, we perturb the sampled instance--state pairs as follows.
\begin{itemize}[leftmargin=1.2em, itemsep=1pt, topsep=2pt]
\item \textbf{Noise.} We add Gaussian noise to the output and hidden channels to encourage robustness to small changes in the cell states.
\item \textbf{Destroy and repair.} With probability $p_{\mathrm{dmg}}$, we reinitialize the output and hidden channels in a few randomly selected neighborhoods that together cover a fraction $\kappa_{\mathrm{dmg}}$ of the cells. The surrounding cells retain their states, giving the rule context for repairing the affected regions. This perturbation is inspired by large-neighborhood search~\citep{lourenco2003iterated,shaw1998using}.
\item \textbf{Reoptimization.} With probability $p_{\mathrm{inst}}$, we rewire a fraction $\kappa_{\mathrm{inst}}$ of the edges while preserving each vertex's degree. We retain the cell states so that
the rule learns to adapt an existing assignment to the modified graph.
\end{itemize}

\begin{takeaway}[Takeaway]
\ours{} combines local updates, random firing, and noise with learned \cP{perception} and \cU{update} rules. These rules determine what each cell gathers from its neighbors and what it retains in memory across steps. We score the energy only at the end of each $N$-step rollout, so the search can pass through higher-energy states on the way to a better solution without incurring an intermediate penalty. \Cref{alg:train} summarizes the training procedure.
\end{takeaway}

\begin{table*}[!t]
\centering
\footnotesize
\setlength{\tabcolsep}{2.5pt}
\caption{MaxCut, MDS, and MaxCl at matched times. One \ours{} model per task
and seed runs at \textcolor{fastc}{fast}, \textcolor{medc}{medium}, and
\textcolor{slowc}{slow} budgets, matched to \textcolor{fastc}{DiffUCO},
\textcolor{medc}{SDDS}, and \textcolor{slowc}{RLSA}. \emph{Gap}: mean per-graph
\% deviation from the table's best objective. \emph{Opt.}: \% of graphs solved
optimally (where Gurobi certifies optimality). $\pm$: std.\ over three seeds.
Bold: best quality per matched-time group. Gurobi's time is when its final solution is first found. E denotes exact solvers, H heuristics, UL unsupervised
learning, and SL supervised learning.}
\label{tab:maxcut}\label{tab:mds}\label{tab:maxcl}
\begin{adjustbox}{max width=\textwidth}
\begin{tabular}{llrrrrrrrrrrrr}
\toprule
& & \multicolumn{4}{c}{MaxCut} & \multicolumn{5}{c}{MDS} & \multicolumn{3}{c}{MaxCl} \\
\cmidrule(lr){3-6} \cmidrule(lr){7-11} \cmidrule(lr){12-14}
& & \multicolumn{2}{c}{BA-small} & \multicolumn{2}{c}{BA-large} & \multicolumn{3}{c}{BA-small} & \multicolumn{2}{c}{BA-large} & \multicolumn{3}{c}{RB-small} \\
\cmidrule(lr){3-4} \cmidrule(lr){5-6} \cmidrule(lr){7-9} \cmidrule(lr){10-11} \cmidrule(lr){12-14}
Method & Type & gap & ms & gap & ms & gap & opt. & ms & gap & ms & gap & opt. & ms \\
\midrule
Gurobi (60s) & E & 0.4087 {\scriptsize$\pm$0.0154} & 4.11\,s & 1.709 {\scriptsize$\pm$0.006} & 48.9\,s & 0 {\scriptsize$\pm$0} & 100.0 {\scriptsize$\pm$0.0} & 0.56\,s & 0.11 {\scriptsize$\pm$0.01} & 19.27\,s & 0 {\scriptsize$\pm$0} & 100.0 {\scriptsize$\pm$0.0} & 1.27\,s \\
\midrule
\textcolor{fastc}{DiffUCO} & UL & \textcolor{fastc}{0.1197} {\scriptsize$\pm$0.0143} & 7.8 & \textcolor{fastc}{0.079} {\scriptsize$\pm$0.002} & 31.6 & \textcolor{fastc}{0.692} {\scriptsize$\pm$0.229} & \textcolor{fastc}{81.0} {\scriptsize$\pm$6.0} & 8.5 & \textcolor{fastc}{0.64} {\scriptsize$\pm$0.01} & 32.2 & \textcolor{fastc}{6.118} {\scriptsize$\pm$0.637} & \textcolor{fastc}{67.3} {\scriptsize$\pm$2.2} & 21.9 \\
\textcolor{medc}{SDDS rKL w/ RL} & UL & \textcolor{medc}{0.0835} {\scriptsize$\pm$0.0215} & 14.1 & \textcolor{medc}{0.102} {\scriptsize$\pm$0.006} & 55.5 & \textcolor{medc}{0.370} {\scriptsize$\pm$0.011} & \textcolor{medc}{89.9} {\scriptsize$\pm$0.5} & 15.0 & \textcolor{medc}{0.55} {\scriptsize$\pm$0.01} & 50.6 & \textcolor{medc}{0.204} {\scriptsize$\pm$0.087} & \textcolor{medc}{96.9} {\scriptsize$\pm$1.3} & 37.7 \\
\textcolor{medc}{SDDS fKL w/ MC} & UL & \textcolor{medc}{0.0435} {\scriptsize$\pm$0.0019} & 14.4 & \textcolor{medc}{0.061} {\scriptsize$\pm$0.008} & 44.0 & \textcolor{medc}{0.649} {\scriptsize$\pm$0.096} & \textcolor{medc}{82.0} {\scriptsize$\pm$2.5} & 15.1 & \textcolor{medc}{0.81} {\scriptsize$\pm$0.04} & 50.5 & \textcolor{medc}{0.428} {\scriptsize$\pm$0.091} & \textcolor{medc}{95.8} {\scriptsize$\pm$0.7} & 37.6 \\
\textcolor{slowc}{RLSA} & H & \textcolor{slowc}{0.1477} {\scriptsize$\pm$0.0068} & 70.0 & \textcolor{slowc}{0.498} {\scriptsize$\pm$0.003} & 172.5 & \textcolor{slowc}{0.227} {\scriptsize$\pm$0.016} & \textcolor{slowc}{93.5} {\scriptsize$\pm$0.5} & 104.1 & \textcolor{slowc}{0.73} {\scriptsize$\pm$0.01} & 266.3 & \textbf{\textcolor{slowc}{0.043}} {\scriptsize$\pm$0.051} & \textbf{\textcolor{slowc}{99.6}} {\scriptsize$\pm$0.3} & 62.3 \\
\midrule
\textcolor{fastc}{NCA-CO fast} & UL & \textbf{\textcolor{fastc}{0.0211}} {\scriptsize$\pm$0.0041} & 6.7 & \textbf{\textcolor{fastc}{0.073}} {\scriptsize$\pm$0.013} & 31.4 & \textbf{\textcolor{fastc}{0.354}} {\scriptsize$\pm$0.073} & \textbf{\textcolor{fastc}{90.2}} {\scriptsize$\pm$2.0} & 8.4 & \textbf{\textcolor{fastc}{0.49}} {\scriptsize$\pm$0.06} & 29.9 & \textbf{\textcolor{fastc}{0.249}} {\scriptsize$\pm$0.065} & \textbf{\textcolor{fastc}{97.9}} {\scriptsize$\pm$1.0} & 18.1 \\
\textcolor{medc}{NCA-CO medium} & UL & \textbf{\textcolor{medc}{0.0111}} {\scriptsize$\pm$0.0018} & 13.2 & \textbf{\textcolor{medc}{0.052}} {\scriptsize$\pm$0.013} & 53.4 & \textbf{\textcolor{medc}{0.206}} {\scriptsize$\pm$0.025} & \textbf{\textcolor{medc}{94.3}} {\scriptsize$\pm$0.6} & 14.7 & \textbf{\textcolor{medc}{0.39}} {\scriptsize$\pm$0.02} & 48.7 & \textbf{\textcolor{medc}{0.130}} {\scriptsize$\pm$0.051} & \textbf{\textcolor{medc}{98.7}} {\scriptsize$\pm$0.8} & 32.1 \\
\textcolor{slowc}{NCA-CO slow} & UL & \textbf{\textcolor{slowc}{0.0011}} {\scriptsize$\pm$0.0004} & 62.5 & \textbf{\textcolor{slowc}{0.018}} {\scriptsize$\pm$0.009} & 172.4 & \textbf{\textcolor{slowc}{0.094}} {\scriptsize$\pm$0.015} & \textbf{\textcolor{slowc}{97.4}} {\scriptsize$\pm$0.3} & 90.6 & \textbf{\textcolor{slowc}{0.20}} {\scriptsize$\pm$0.01} & 265.6 & \textcolor{slowc}{0.114} {\scriptsize$\pm$0.058} & \textcolor{slowc}{98.9} {\scriptsize$\pm$0.7} & 48.6 \\
\bottomrule
\end{tabular}
\end{adjustbox}
\end{table*}
\begin{table}[htbp]
\centering
\footnotesize
\setlength{\tabcolsep}{2.5pt}
\caption{MIS results. Protocol and notation as in \cref{tab:maxcut}; KaMIS is
timed like Gurobi.}
\label{tab:mis}
\begin{adjustbox}{max width=\columnwidth}
\begin{tabular}{llrrrrr}
\toprule
& & \multicolumn{3}{c}{RB-small} & \multicolumn{2}{c}{RB-large} \\
\cmidrule(lr){3-5} \cmidrule(lr){6-7}
Method & Type & gap & opt. & ms & gap & ms \\
\midrule
Gurobi (60s) & E & 0 {\scriptsize$\pm$0} & 100.0 {\scriptsize$\pm$0.0} & 1.88\,s & 5.303 {\scriptsize$\pm$0.309} & 33.86\,s \\
KaMIS (60s) & H & 0 {\scriptsize$\pm$0} & 100.0 {\scriptsize$\pm$0.0} & 670 & 0.012 {\scriptsize$\pm$0.005} & 20.1\,s \\
\midrule
\textcolor{fastc}{DiffUCO} & UL & \textcolor{fastc}{2.36} {\scriptsize$\pm$0.15} & \textcolor{fastc}{56.2} {\scriptsize$\pm$2.7} & 19.1 & \textcolor{fastc}{4.347} {\scriptsize$\pm$0.094} & 215 \\
\textcolor{medc}{SDDS rKL w/ RL} & UL & \textcolor{medc}{1.26} {\scriptsize$\pm$0.23} & \textcolor{medc}{75.1} {\scriptsize$\pm$4.8} & 34.6 & \textcolor{medc}{3.411} {\scriptsize$\pm$0.136} & 360 \\
\textcolor{medc}{SDDS fKL w/ MC} & UL & \textcolor{medc}{1.60} {\scriptsize$\pm$0.17} & \textcolor{medc}{68.2} {\scriptsize$\pm$3.7} & 35.0 & \textcolor{medc}{6.088} {\scriptsize$\pm$0.112} & 362 \\
\textcolor{slowc}{RLSA} & H & \textcolor{slowc}{0.69} {\scriptsize$\pm$0.09} & \textcolor{slowc}{85.6} {\scriptsize$\pm$1.7} & 113.2 & \textcolor{slowc}{5.247} {\scriptsize$\pm$0.031} & 198.4 \\
\midrule
\textcolor{fastc}{NCA-CO fast} & UL & \textbf{\textcolor{fastc}{0.65}} {\scriptsize$\pm$0.27} & \textbf{\textcolor{fastc}{86.3}} {\scriptsize$\pm$5.7} & 17.4 & \textbf{\textcolor{fastc}{3.405}} {\scriptsize$\pm$0.270} & 214.2 \\
\textcolor{medc}{NCA-CO medium} & UL & \textbf{\textcolor{medc}{0.38}} {\scriptsize$\pm$0.24} & \textbf{\textcolor{medc}{91.9}} {\scriptsize$\pm$5.0} & 30.7 & \textbf{\textcolor{medc}{2.976}} {\scriptsize$\pm$0.343} & 346.3 \\
\textcolor{slowc}{NCA-CO slow} & UL & \textbf{\textcolor{slowc}{0.15}} {\scriptsize$\pm$0.12} & \textbf{\textcolor{slowc}{96.8}} {\scriptsize$\pm$2.6} & 90.2 & \textbf{\textcolor{slowc}{3.519}} {\scriptsize$\pm$0.268} & 197.0 \\
\bottomrule
\end{tabular}
\end{adjustbox}
\end{table}
\begin{table*}[!t]
\centering
\footnotesize
\setlength{\tabcolsep}{2.5pt}
\caption{MaxCut on unseen graph families, with models trained on BA-small.
Protocol and notation as in \cref{tab:maxcut}. Bold compares learned methods only. For
Gset, gaps are relative to the published best-known cuts.}
\label{tab:ood-maxcut}
\begin{adjustbox}{max width=\textwidth}
\begin{tabular}{lrrrrrrr}
\toprule
& \multicolumn{1}{c}{ER} & \multicolumn{1}{c}{HK} & \multicolumn{1}{c}{WS} & \multicolumn{1}{c}{RR-3} & \multicolumn{1}{c}{RR-8} & \multicolumn{1}{c}{RGG} & \multicolumn{1}{c}{Gset} \\
\cmidrule(lr){2-2} \cmidrule(lr){3-3} \cmidrule(lr){4-4} \cmidrule(lr){5-5} \cmidrule(lr){6-6} \cmidrule(lr){7-7} \cmidrule(lr){8-8}
Method & gap & gap & gap & gap & gap & gap & gap \\
\midrule
Gurobi (60\,s) & 0.321 & 0.359 & 0.410 & 0.071 & 0.264 & 0.011 & 0.854 \\
MQLib (10\,s; Gset 60\,s) & 0 & 0 & 0.001 & 0 & 0 & 0.001 & 0.064 \\
RLSA & 0.217 & 0.374 & 1.149 & 1.157 & 0.293 & 1.443 & 0.640 \\
\midrule
\textcolor{fastc}{DiffUCO} & \textcolor{fastc}{0.186} {\scriptsize$\pm$0.018} & \textcolor{fastc}{0.122} {\scriptsize$\pm$0.028} & \textcolor{fastc}{7.163} {\scriptsize$\pm$1.049} & \textbf{\textcolor{fastc}{0.066}} {\scriptsize$\pm$0.001} & \textcolor{fastc}{0.067} {\scriptsize$\pm$0.009} & \textcolor{fastc}{8.259} {\scriptsize$\pm$1.648} & \textcolor{fastc}{0.896} {\scriptsize$\pm$0.150} \\
\textcolor{medc}{SDDS rKL} & \textcolor{medc}{0.082} {\scriptsize$\pm$0.023} & \textcolor{medc}{0.108} {\scriptsize$\pm$0.011} & \textcolor{medc}{5.287} {\scriptsize$\pm$1.898} & \textbf{\textcolor{medc}{0.030}} {\scriptsize$\pm$0.003} & \textcolor{medc}{0.076} {\scriptsize$\pm$0.013} & \textcolor{medc}{7.835} {\scriptsize$\pm$0.896} & \textcolor{medc}{0.611} {\scriptsize$\pm$0.095} \\
\textcolor{medc}{SDDS fKL} & \textcolor{medc}{0.051} {\scriptsize$\pm$0.009} & \textcolor{medc}{0.080} {\scriptsize$\pm$0.008} & \textcolor{medc}{6.850} {\scriptsize$\pm$3.484} & \textcolor{medc}{0.419} {\scriptsize$\pm$0.018} & \textcolor{medc}{0.061} {\scriptsize$\pm$0.006} & \textcolor{medc}{7.606} {\scriptsize$\pm$2.663} & \textcolor{medc}{1.727} {\scriptsize$\pm$0.617} \\
\midrule
\textcolor{fastc}{NCA-CO fast} & \textbf{\textcolor{fastc}{0.035}} {\scriptsize$\pm$0.007} & \textbf{\textcolor{fastc}{0.055}} {\scriptsize$\pm$0.011} & \textbf{\textcolor{fastc}{0.207}} {\scriptsize$\pm$0.149} & \textcolor{fastc}{0.238} {\scriptsize$\pm$0.078} & \textbf{\textcolor{fastc}{0.033}} {\scriptsize$\pm$0.008} & \textbf{\textcolor{fastc}{0.457}} {\scriptsize$\pm$0.151} & \textbf{\textcolor{fastc}{0.329}} {\scriptsize$\pm$0.161} \\
\textcolor{medc}{NCA-CO medium} & \textbf{\textcolor{medc}{0.018}} {\scriptsize$\pm$0.008} & \textbf{\textcolor{medc}{0.033}} {\scriptsize$\pm$0.004} & \textbf{\textcolor{medc}{0.119}} {\scriptsize$\pm$0.103} & \textcolor{medc}{0.130} {\scriptsize$\pm$0.069} & \textbf{\textcolor{medc}{0.025}} {\scriptsize$\pm$0.003} & \textbf{\textcolor{medc}{0.281}} {\scriptsize$\pm$0.117} & \textbf{\textcolor{medc}{0.245}} {\scriptsize$\pm$0.104} \\
\textcolor{slowc}{NCA-CO slow} & \textbf{\textcolor{slowc}{0.003}} {\scriptsize$\pm$0.003} & \textbf{\textcolor{slowc}{0.015}} {\scriptsize$\pm$0.006} & \textbf{\textcolor{slowc}{0.114}} {\scriptsize$\pm$0.127} & \textbf{\textcolor{slowc}{0.007}} {\scriptsize$\pm$0.003} & \textbf{\textcolor{slowc}{0.006}} {\scriptsize$\pm$0.004} & \textbf{\textcolor{slowc}{0.268}} {\scriptsize$\pm$0.109} & \textbf{\textcolor{slowc}{0.243}} {\scriptsize$\pm$0.152} \\
\bottomrule
\end{tabular}
\end{adjustbox}
\vspace{8pt}
\caption{MDS on unseen graph families, with models trained on BA-small. Bold compares learned methods only.
Protocol and notation as in \cref{tab:maxcut}.}
\label{tab:ood-mds}
\begin{adjustbox}{max width=\textwidth}
\begin{tabular}{lrrrrrrrr}
\toprule
& \multicolumn{1}{c}{ER} & \multicolumn{2}{c}{HK} & \multicolumn{1}{c}{WS} & \multicolumn{1}{c}{RR-3} & \multicolumn{1}{c}{RR-8} & \multicolumn{2}{c}{RGG} \\
\cmidrule(lr){2-2} \cmidrule(lr){3-4} \cmidrule(lr){5-5} \cmidrule(lr){6-6} \cmidrule(lr){7-7} \cmidrule(lr){8-9}
Method & gap & gap & opt. & gap & gap & gap & gap & opt. \\
\midrule
Gurobi (60\,s) & 4.05 & 0 & 100.0 & 0 & 0.68 & 2.88 & 0 & 100.0 \\
RLSA & 3.98 & 0.073 & 98.0 & 8.30 & 4.16 & 6.72 & 2.56 & 26.0 \\
\midrule
\textcolor{fastc}{DiffUCO} & \textcolor{fastc}{99.29} {\scriptsize$\pm$12.18} & \textcolor{fastc}{0.400} {\scriptsize$\pm$0.116} & \textcolor{fastc}{90.0} {\scriptsize$\pm$3.0} & \textcolor{fastc}{309.99} {\scriptsize$\pm$10.85} & \textcolor{fastc}{64.70} {\scriptsize$\pm$1.88} & \textcolor{fastc}{89.28} {\scriptsize$\pm$0.80} & \textcolor{fastc}{75.53} {\scriptsize$\pm$6.07} & \textcolor{fastc}{0.0} {\scriptsize$\pm$0.0} \\
\textcolor{medc}{SDDS rKL} & \textcolor{medc}{70.59} {\scriptsize$\pm$6.36} & \textcolor{medc}{0.258} {\scriptsize$\pm$0.088} & \textcolor{medc}{93.7} {\scriptsize$\pm$2.3} & \textcolor{medc}{174.72} {\scriptsize$\pm$65.43} & \textcolor{medc}{67.97} {\scriptsize$\pm$5.93} & \textcolor{medc}{89.95} {\scriptsize$\pm$2.26} & \textcolor{medc}{63.13} {\scriptsize$\pm$1.76} & \textcolor{medc}{0.0} {\scriptsize$\pm$0.0} \\
\textcolor{medc}{SDDS fKL} & \textcolor{medc}{106.90} {\scriptsize$\pm$5.41} & \textcolor{medc}{0.491} {\scriptsize$\pm$0.080} & \textcolor{medc}{87.7} {\scriptsize$\pm$2.1} & \textcolor{medc}{367.03} {\scriptsize$\pm$33.05} & \textcolor{medc}{63.05} {\scriptsize$\pm$0.79} & \textcolor{medc}{88.89} {\scriptsize$\pm$1.27} & \textcolor{medc}{70.63} {\scriptsize$\pm$2.58} & \textcolor{medc}{0.0} {\scriptsize$\pm$0.0} \\
\midrule
\textcolor{fastc}{NCA-CO fast} & \textbf{\textcolor{fastc}{1.22}} {\scriptsize$\pm$0.12} & \textbf{\textcolor{fastc}{0.270}} {\scriptsize$\pm$0.131} & \textbf{\textcolor{fastc}{93.3}} {\scriptsize$\pm$3.1} & \textbf{\textcolor{fastc}{6.26}} {\scriptsize$\pm$0.90} & \textbf{\textcolor{fastc}{7.48}} {\scriptsize$\pm$9.53} & \textbf{\textcolor{fastc}{2.65}} {\scriptsize$\pm$0.55} & \textbf{\textcolor{fastc}{1.27}} {\scriptsize$\pm$0.66} & \textbf{\textcolor{fastc}{58.7}} {\scriptsize$\pm$17.9} \\
\textcolor{medc}{NCA-CO medium} & \textbf{\textcolor{medc}{0.78}} {\scriptsize$\pm$0.06} & \textbf{\textcolor{medc}{0.143}} {\scriptsize$\pm$0.044} & \textbf{\textcolor{medc}{96.3}} {\scriptsize$\pm$1.2} & \textbf{\textcolor{medc}{4.15}} {\scriptsize$\pm$0.71} & \textbf{\textcolor{medc}{5.87}} {\scriptsize$\pm$7.73} & \textbf{\textcolor{medc}{2.03}} {\scriptsize$\pm$0.54} & \textbf{\textcolor{medc}{0.71}} {\scriptsize$\pm$0.25} & \textbf{\textcolor{medc}{75.0}} {\scriptsize$\pm$7.9} \\
\textcolor{slowc}{NCA-CO slow} & \textbf{\textcolor{slowc}{0.17}} {\scriptsize$\pm$0.04} & \textbf{\textcolor{slowc}{0.091}} {\scriptsize$\pm$0.023} & \textbf{\textcolor{slowc}{97.7}} {\scriptsize$\pm$0.6} & \textbf{\textcolor{slowc}{1.68}} {\scriptsize$\pm$0.54} & \textbf{\textcolor{slowc}{3.85}} {\scriptsize$\pm$5.90} & \textbf{\textcolor{slowc}{0.62}} {\scriptsize$\pm$0.22} & \textbf{\textcolor{slowc}{0.23}} {\scriptsize$\pm$0.09} & \textbf{\textcolor{slowc}{91.7}} {\scriptsize$\pm$3.5} \\
\bottomrule
\end{tabular}
\end{adjustbox}
\end{table*}

\subsection{\ours{} at test time}
\label{sec:level4}

Different runs of the learned rule can reach different solutions on the same instance. At test time, we therefore run $K$ rollouts per instance, each for up to $D$ steps. We sample the initial states and firing masks independently across rollouts.

\textbf{Niche-capped halving.}
Several rollouts can reach nearly identical assignments. To allocate the remaining steps across distinct assignments, we adapt niche-capped halving from parallel trials of grid NCAs~\citep{etcheverry2026reasoning}. At each checkpoint $t_1<\dots<t_r$, we group the live rollouts by a key computed from their current decoded assignments. Each group forms a \emph{niche}. Within each niche, we rank rollouts by the lowest energy they have reached so far. We retain half of the live rollouts, subject to a cap per niche. We consider the best rollout from each niche first, then the second best from each, and so on. Among rollouts with the same within-niche rank, we give priority to the one with lower best energy. This combines the clearing principle from evolutionary search~\citep{petrowski1996clearing} with a successive-halving budget~\citep{karnin2013almost,jamieson2016non}.

To construct the key, we sample a set $\Lambda$ of a few dozen vertices uniformly at random and keep it fixed throughout the search. After accounting for the symmetries of the problem, we use the decoded values on $\Lambda$ as the key. For two fixed, symmetry-aligned assignments that differ on a fraction $\epsilon$ of the vertices, the keys agree whenever $\Lambda$ misses all vertices on which they differ. When $|\Lambda|$ is small relative to the graph, this occurs with probability approximately $(1-\epsilon)^{|\Lambda|}$. Near-identical assignments can therefore share a niche, while assignments that differ at many vertices are more likely to occupy distinct niches.


\textbf{Implementation details.}
We parallelize cell updates and reuse computations across steps and rollouts.
\begin{itemize}[leftmargin=1.2em, itemsep=1pt, topsep=2pt]
\item \textbf{Parallel updates.} At each step, all firing cells read
neighbor states from the previous step. We can therefore evaluate their
updates in parallel across cells and rollouts.

\item \textbf{Skipping idle cells.} We compute perceptions and updates
only for firing cells. The aggregation work scales with the sum of their
degrees, and the number of update evaluations equals the number of firing
cells. With confidence-adaptive firing, both costs decrease as fewer cells
fire. During training, we store perception and update activations only
for firing cells, reducing memory use during BPTT.

\item \textbf{Precomputed attention weights.} Attention weights depend
only on edge attributes. We compute them once per instance and reuse
them at every step across all $K$ rollouts.

\item \textbf{Cached projections.} We cache the projected states
$U_\ell x_j$ used in neighborhood aggregation. After each step, we
refresh the projections only for cells that fired. Their neighbors
can then read the cached values at the next step.

\item \textbf{In-place halving.} At each halving checkpoint, we mask
out the discarded rollouts. The surviving rollouts continue in their
original batch positions, avoiding the cost of copying or repacking
their states.
\end{itemize}

\begin{takeaway}[Takeaway]
At test time, \ours{} explores multiple assignments through parallel
rollouts. Niche-capped halving limits how many rollouts with similar
assignments continue. We reduce computation by updating only firing
cells and reusing attention weights and cached projections.
\end{takeaway}

\section{Experiments}
\label{sec:experiments}

We evaluate \ours{} on Maximum Cut (MaxCut), Minimum Dominating Set
(MDS), Maximum Independent Set (MIS), and Maximum Clique (MaxCl).
\Cref{tab:tasks_overview} shows how we formulate each task within our framework. We first compare solution quality at matched inference times, then examine how the learned rule transfers to graph families unseen during training.

\paragraph{Evaluation protocol.}
For each task and training seed, we use a single trained model at three
inference budgets. We configure \textcolor{fastc}{\ours{} fast} to match the runtime of DiffUCO~\citep{sanokowski2024diffusion}, \textcolor{medc}{\ours{} medium} to match SDDS~\citep{sanokowski2025scalable}, and \textcolor{slowc}{\ours{} slow} to match RLSA~\citep{feng2025regularized}. These configurations vary the number of rollouts $K$ and steps $D$. The labels follow the usual runtime ordering. On RB-large MIS, RLSA runs faster than both DiffUCO and SDDS.

\Cref{tab:maxcut,tab:mis} report the mean per-graph gap to a reference solution. For each graph, the reference is the best solution found by any evaluated method, including Gurobi and, for MIS, KaMIS. Boldface marks the best result within each matched-time group.

\begin{table*}[!t]
\centering
\footnotesize
\setlength{\tabcolsep}{2.5pt}
\caption{MIS on unseen graph families, with models trained on RB-small. Bold compares learned methods only.
Protocol and notation as in \cref{tab:maxcut}.}
\label{tab:ood-mis}
\begin{adjustbox}{max width=\textwidth}
\begin{tabular}{lrrrrrrrrrr}
\toprule
& \multicolumn{1}{c}{ER} & \multicolumn{2}{c}{HK} & \multicolumn{2}{c}{WS} & \multicolumn{1}{c}{RR-3} & \multicolumn{2}{c}{RGG} & \multicolumn{1}{c}{ER-0.15} & \multicolumn{1}{c}{ER-[700-800]} \\
\cmidrule(lr){2-2} \cmidrule(lr){3-4} \cmidrule(lr){5-6} \cmidrule(lr){7-7} \cmidrule(lr){8-9} \cmidrule(lr){10-10} \cmidrule(lr){11-11}
Method & gap & gap & opt. & gap & opt. & gap & gap & opt. & gap & gap \\
\midrule
Gurobi (60\,s) & 0.263 & 0 & 100.0 & 0 & 100.0 & 0.008 & 0 & 100.0 & 5.96 & 28.03 \\
KaMIS (60\,s) & 0 & 0 & 100.0 & 0 & 100.0 & 0 & 0 & 100.0 & 0 & 2.87 \\
RLSA & 0.050 & 0 & 100.0 & 0.18 & 88.0 & 0.190 & 0.014 & 99.0 & 0.26 & 2.94 \\
\midrule
\textcolor{fastc}{DiffUCO} & \textcolor{fastc}{7.367} {\scriptsize$\pm$0.775} & \textcolor{fastc}{3.241} {\scriptsize$\pm$0.757} & \textcolor{fastc}{1.3} {\scriptsize$\pm$2.3} & \textcolor{fastc}{4.68} {\scriptsize$\pm$1.14} & \textcolor{fastc}{2.3} {\scriptsize$\pm$1.5} & \textcolor{fastc}{11.189} {\scriptsize$\pm$0.880} & \textcolor{fastc}{1.994} {\scriptsize$\pm$0.406} & \textcolor{fastc}{21.7} {\scriptsize$\pm$7.6} & \textcolor{fastc}{3.20} {\scriptsize$\pm$0.55} & \textbf{\textcolor{fastc}{3.44}} {\scriptsize$\pm$0.14} \\
\textcolor{medc}{SDDS rKL} & \textcolor{medc}{3.447} {\scriptsize$\pm$1.462} & \textcolor{medc}{1.412} {\scriptsize$\pm$1.069} & \textcolor{medc}{25.0} {\scriptsize$\pm$17.6} & \textcolor{medc}{1.74} {\scriptsize$\pm$0.13} & \textcolor{medc}{22.7} {\scriptsize$\pm$4.0} & \textcolor{medc}{5.947} {\scriptsize$\pm$1.929} & \textcolor{medc}{1.109} {\scriptsize$\pm$0.197} & \textcolor{medc}{42.7} {\scriptsize$\pm$5.5} & \textcolor{medc}{1.91} {\scriptsize$\pm$0.31} & \textbf{\textcolor{medc}{1.63}} {\scriptsize$\pm$0.81} \\
\textcolor{medc}{SDDS fKL} & \textcolor{medc}{7.340} {\scriptsize$\pm$4.535} & \textcolor{medc}{5.424} {\scriptsize$\pm$1.006} & \textcolor{medc}{0.3} {\scriptsize$\pm$0.6} & \textcolor{medc}{3.14} {\scriptsize$\pm$0.56} & \textcolor{medc}{6.3} {\scriptsize$\pm$3.5} & \textcolor{medc}{12.811} {\scriptsize$\pm$1.697} & \textcolor{medc}{1.838} {\scriptsize$\pm$0.380} & \textcolor{medc}{22.7} {\scriptsize$\pm$11.6} & \textcolor{medc}{1.96} {\scriptsize$\pm$0.09} & \textcolor{medc}{2.52} {\scriptsize$\pm$0.32} \\
\midrule
\textcolor{fastc}{NCA-CO fast} & \textbf{\textcolor{fastc}{0.815}} {\scriptsize$\pm$0.858} & \textbf{\textcolor{fastc}{0.210}} {\scriptsize$\pm$0.163} & \textbf{\textcolor{fastc}{79.7}} {\scriptsize$\pm$15.2} & \textbf{\textcolor{fastc}{0.41}} {\scriptsize$\pm$0.40} & \textbf{\textcolor{fastc}{75.7}} {\scriptsize$\pm$22.2} & \textbf{\textcolor{fastc}{0.743}} {\scriptsize$\pm$0.674} & \textbf{\textcolor{fastc}{0.148}} {\scriptsize$\pm$0.183} & \textbf{\textcolor{fastc}{91.3}} {\scriptsize$\pm$9.9} & \textbf{\textcolor{fastc}{1.25}} {\scriptsize$\pm$0.58} & \textcolor{fastc}{5.41} {\scriptsize$\pm$0.53} \\
\textcolor{medc}{NCA-CO medium} & \textbf{\textcolor{medc}{0.695}} {\scriptsize$\pm$0.793} & \textbf{\textcolor{medc}{0.162}} {\scriptsize$\pm$0.140} & \textbf{\textcolor{medc}{83.0}} {\scriptsize$\pm$14.5} & \textbf{\textcolor{medc}{0.22}} {\scriptsize$\pm$0.22} & \textbf{\textcolor{medc}{86.3}} {\scriptsize$\pm$12.9} & \textbf{\textcolor{medc}{0.588}} {\scriptsize$\pm$0.572} & \textbf{\textcolor{medc}{0.055}} {\scriptsize$\pm$0.083} & \textbf{\textcolor{medc}{96.3}} {\scriptsize$\pm$5.5} & \textbf{\textcolor{medc}{0.80}} {\scriptsize$\pm$0.48} & \textcolor{medc}{4.24} {\scriptsize$\pm$0.77} \\
\textcolor{slowc}{NCA-CO slow} & \textbf{\textcolor{slowc}{0.471}} {\scriptsize$\pm$0.607} & \textbf{\textcolor{slowc}{0.092}} {\scriptsize$\pm$0.082} & \textbf{\textcolor{slowc}{89.7}} {\scriptsize$\pm$9.5} & \textbf{\textcolor{slowc}{0.12}} {\scriptsize$\pm$0.18} & \textbf{\textcolor{slowc}{92.3}} {\scriptsize$\pm$10.8} & \textbf{\textcolor{slowc}{0.371}} {\scriptsize$\pm$0.380} & \textbf{\textcolor{slowc}{0.040}} {\scriptsize$\pm$0.057} & \textbf{\textcolor{slowc}{97.3}} {\scriptsize$\pm$3.8} & \textbf{\textcolor{slowc}{0.35}} {\scriptsize$\pm$0.20} & \textbf{\textcolor{slowc}{2.98}} {\scriptsize$\pm$0.64} \\
\bottomrule
\end{tabular}
\end{adjustbox}
\end{table*}
\paragraph{Solution quality at matched inference times.}
\ours{} achieves the smallest mean gap or ties for it in most matched-time comparisons, and its gap decreases as the rollout budget $K \times D$ increases. On MaxCl, for example, \ours{} fast reduces the mean gap from $6.12\%$ for DiffUCO to $0.25\%$ while using less inference time. RLSA retains an advantage on MaxCl at its own budget.

On some benchmarks, the fast configuration also outperforms methods with larger budgets. On BA-small MaxCut, \ours{} fast finds larger cuts than every baseline, using half the runtime of SDDS and one tenth that of RLSA. On BA-large MDS, it finds smaller dominating sets than every learned and sampling baseline while using about one ninth of RLSA's runtime.

\paragraph{Comparison with conventional solvers.}
On the benchmarks where Gurobi certifies optimality (BA-small MDS,
RB-small MIS, and MaxCl), \ours{} finds an optimal solution on $98.9$--$99.9\%$ of graphs (see \cref{tab:gurobi-time}), depending on the benchmark. On every remaining graph, its solution is within one vertex of the optimum. Its median runtimes are $150$--$350$ times shorter than Gurobi's (\cref{tab:gurobi-time}).

On the two BA MaxCut benchmarks, \ours{} finds larger cuts on average
than Gurobi. On RB-large MIS, it also finds larger independent sets than Gurobi, with runtimes in milliseconds versus seconds. Gurobi achieves a smaller gap on BA-large MDS, and KaMIS achieves a smaller gap on RB-large MIS. In these two comparisons, the solvers use $70$--$100$ times the runtime of \ours{}.

\paragraph{Transfer to unseen graph families.}
\label{par:ood}
We evaluate the models trained on BA-small (MaxCut and MDS) and RB-small (MIS) on new graph families, using the same inference settings as in \cref{tab:maxcut,tab:mis}. While RLSA is not learned and thus not concerned with out-of-distribution generalization, we still include it as a training-free reference, like Gurobi and KaMIS. Results appear in \cref{tab:ood-maxcut,tab:ood-mds,tab:ood-mis}, with graph families described in \cref{app:ood-data}.

On MaxCut, all learned methods achieve gaps below $0.2\%$ on ER, HK, and RR-8 graphs. The differences are larger on WS and RGG graphs, where the diffusion samplers' gaps reach $5$--$8.3\%$ while \ours{} stays below $0.5\%$. On MDS, both diffusion samplers achieve gaps below $0.5\%$ on HK graphs. On the other families, their dominating sets are $1.6$--$4.7$ times the reference size, while the gap of \ours{} stays below $7.5\%$. On sparse MIS families, the mean gap of DiffUCO is $9$--$15$ times that of \ours{} fast, even though both models were trained on dense RB graphs.

Gset also tests transfer to larger graphs, with instances three to four times the size of the training graphs. Here \ours{} comes closer to the best-known cuts than every other learned method, RLSA, and Gurobi. Only MQLib, run for $60$\,s, achieves a smaller gap.

\paragraph{Training cost.}
Training one \ours{} model takes approximately three A100-hours. For context, DiffUCO reports about two days of A100 training for MVC on RB-200~\citep{sanokowski2024diffusion}, and SDDS reports nearly two days for a 12-step model trained for 2{,}000 epochs on 100-node RB graphs for MIS~\citep{sanokowski2025scalable}. These figures come from different training benchmarks.

\section{Conclusion}

\ours{} learns a local update rule for combinatorial optimization on
graphs. Each vertex uses information from its neighborhood to update its
state. Repeated updates produce a solution for the whole graph. Training
requires no labeled solutions. We draw states from a persistent pool,
perturb them, and apply the rule for $N$ steps. The training loss
evaluates the objective at the end of each rollout. We then return the
updated states to the pool so that later rollouts can continue from them.
At test time, we can run more rollouts or let each rollout run longer.

We use the same architecture for maximum cut, minimum dominating set, maximum independent set, and maximum clique. Across these tasks, \ours{} achieves or ties for the smallest mean gap to the reference solution in 20 of 21 comparisons at matched inference times with DiffUCO, SDDS, and RLSA.
The learned rules also transfer to graph families unseen during training. For example, on Watts--Strogatz and random geometric graphs, the MaxCut
rule trained on BA-small achieves a mean gap below $0.5\%$ at all three
inference budgets. The diffusion samplers have mean gaps above $5\%$ on both families.

\paragraph{Limitations and future work.} Late in a rollout, most vertices selected to update keep their current assignment. Some steps change just one assignment, and others change none (\cref{app:rollouts}). Each selected vertex still requires an
evaluation of the update network, so even a single change can take
several network evaluations. A greedy heuristic or simulated annealing can sometimes make the same change in one move.

One direction is to use a cheap heuristic for routine moves and apply the learned rule when the search stalls. Another is to learn which vertices should update at each step. Both approaches aim to reduce the cost of a rollout while preserving solution quality. Finally, \ours{} returns a solution without certifying that it is optimal.

\section*{Declaration of Generative AI Use}

During the preparation of this work, the authors used Claude Code
(Anthropic) and Codex (OpenAI) to assist with coding and writing.
The authors reviewed and edited the output as needed and take
full responsibility for the content of the publication.

\bibliography{ref}
\bibliographystyle{icml2026}

\newpage
\appendix
\onecolumn


\section{Experiments}
\label{app:experiments}
\subsection{Training algorithm}
The training process is summarized in \cref{alg:train}.
\begin{algorithm}[t]
\caption{Training \ours}
\label{alg:train}
\begin{algorithmic}[1]
\REQUIRE instance distribution $\mathcal D$; pool size $M$; batch $B$ with $B_{\mathrm{fresh}}$ fresh entries; unroll length $N$
\STATE $\mathcal B\gets\{(G_k,x_k)\}_{k\le M}$, $G_k\sim\mathcal D$, random states
\REPEAT
  \STATE draw $B$ entries of $\mathcal B$; replace $B_{\mathrm{fresh}}$ by fresh ones
  \FORALL{drawn entries $(G,x)$ that are not fresh}
    \STATE $x\gets\Pi(x+\sigma\zeta)$, $\zeta\sim\mathcal N(0,I)$ \COMMENT{temperature}
    \STATE w.p.\ $p_{\mathrm{dmg}}$: reset cells \COMMENT{destroy}
    \STATE w.p.\ $p_{\mathrm{inst}}$: $G\gets G'$, keep $x$ \COMMENT{reoptimize}
  \ENDFOR
  \STATE $\cP{\omega^\ell_{ij}\gets\phi_\ell(e_{ij})}$ for all edges and heads
  \FOR{$t=1$ \textbf{to} $N$}
    \STATE $\cP{z_i}\gets\cP{[x_i;\,\rho_\ell\mset{\omega^\ell_{ij}U_\ell x_j}_{\ell\le L}]}$ for all $i$
    \STATE $\cF{m_i\sim\Bern(\pfire)}$; $x_i\gets\Pi\bigl(x_i+\cF{m_i}\,\cU{f_\theta(z_i)}\bigr)$
  \ENDFOR
  \STATE estimate $\mathcal{L}$ from the batch
  \STATE update $\theta,\phi,U$ by BPTT
  \STATE write the final states, detached, back into $\mathcal B$
\UNTIL{the training budget is spent}
\end{algorithmic}
\end{algorithm}
\subsection{Main Baselines}
For DiffUCO and SDDS, we use the checkpoints released in their official repositories and run their evaluation code (8 samples per graph, with their conditional-expectation rounding) on our test graphs. For RLSA, we use its official code and hyperparameters; for MDS, which its code does not cover, we use our own adaptation, with hyperparameters we tuned.

\subsection{Tasks}
An overview of the four tasks and how they fit the framework we work with is presented in Table~\ref{tab:tasks_overview}.
\begin{table}[htbp]
\centering\small
\setlength{\tabcolsep}{3pt}
\newcolumntype{L}[1]{>{\raggedright\arraybackslash}p{#1}}
\caption{Overview of the four tasks, with the Game of Life for comparison. $E(S)$ is the set of edges with both ends in $S$, $\bar E(S)$ the set of pairs of $S$ not joined in the graph, and $\lambda>1$ a penalty.}
\label{tab:tasks_overview}
\label{tab:problems}
\begin{tabular}{@{}L{2.4cm}L{3.0cm}L{3.4cm}L{2.5cm}L{4.9cm}@{}}
\toprule
Task & Graph the automaton runs on & \cP{Neighbors of a cell} & Value of a cell & Energy (minimized)\\
\midrule

MaxCut & the graph & its neighbors in the graph & side of the cut, $s_i\in\{-1,+1\}$ & $\sum_{(i,j)\in E}w_{ij}\,s_is_j$\\
MDS & the graph & its neighbors in the graph & in or out of $S$ & $|S|+\lambda\,\bigl|\{i\notin S:\nb i\cap S=\varnothing\}\bigr|$\\
MIS & the graph & its neighbors in the graph & in or out of $S$ & $-|S|+\lambda\,|E(S)|$\\
MaxCl & the complement of the graph & the vertices \emph{not} joined to it in the graph & in or out of $S$ & $-|S|+\lambda\,|\bar E(S)|$\\
\bottomrule
\end{tabular}
\end{table}
\subsection{Inference hyperparameters}

The complete configurations for all seven benchmarks and
three inference budgets are available in our
\href{https://github.com/Idriss-Malek/NCACO/blob/main/configs/inference.yaml}
{GitHub repository}.
\paragraph{Time to optimality.}
We run \ours{} with $K=64$ rollouts, no halving,
and a destroy step every 48 iterations with $q=0.008$.
We use $p_{\mathrm{hi}}=0.5$, $p_{\mathrm{lo}}=0.25$,
$c_{\mathrm{thr}}=0.95$, and $\sigma_{\mathrm{test}}=0.05$,
with 32 graphs per batch. We stop when the known optimum
is reached or after $10^5$ steps.
\begin{table}[htbp]
\centering
\caption{Success and time to the optimal value per graph, on BA-small (MDS) and RB-small (MIS, MaxCl). Gurobi proves every graph optimal. Its time displayed is until it first finds the optimal solution. Times: median / 90th percentile.}
\label{tab:gurobi-time}
\small
\setlength{\tabcolsep}{4pt}
\begin{tabular}{lccc}
\toprule
Task & NCA-CO reaches & NCA-CO (ms) & Gurobi (s) \\
\midrule
MaxCl  & 99.9\% & 2.7 / 4.1  & 0.96 / 2.5   \\
MIS & 99.7\% & 5.3 / 83   & 1.0 / 4.3    \\
MDS & 98.9\% & 2.5 / 9.8  & 0.39 / 1.25  \\
\bottomrule
\end{tabular}
\end{table}
\subsection{Training hyperparameters}
The complete training hyperparameters and task-specific
entropy schedules are provided in our
\href{https://github.com/Idriss-Malek/NCACO/tree/main/configs}
{GitHub repository}.
\subsection{Hardware}
All GPU methods (\ours{}, DiffUCO, SDDS and RLSA) are timed on a single NVIDIA A100 (40 GB) GPU. Gurobi 13.0 and KaMIS (ReduMIS) run on an Intel Core i9-14900HX CPU (24 cores, 32 threads): Gurobi with 6 threads per instance, four instances at a time. KaMIS runs single-threaded, 16 instances at a time. Both run with a 60 s limit per instance. For KaMIS and Gurobi, time displayed in main tables is time to final solution found.

\subsection{Data}
\label{app:data}

We use the benchmarks of DiffUCO~\citep{sanokowski2024diffusion} and SDDS~\citep{sanokowski2025scalable}: Barab\'asi--Albert (BA) graphs~\citep{barabasi1999emergence} for maximum cut and minimum dominating set, and RB graphs~\citep{xu2000exact,Xu2007RandomCS} for maximum independent set and maximum clique. \Cref{tab:data} summarizes the test sets. The dataset generation code is available in our
\href{https://github.com/Idriss-Malek/NCACO/blob/main/ncaco/data.py}
{GitHub repository}.

\paragraph{Maximum clique.} A maximum clique of $G$ is a maximum independent set of its complement $\bar G$. We therefore run the independent-set model on the complements of the RB-small graphs. DiffUCO and SDDS use the same reduction: they minimize the independent-set energy of $\bar G$, but pass messages on $G$.

\begin{table}[htbp]
\centering\small
\caption{Test sets: three seeds of 500 graphs each. Edge counts and degrees are means over the 1{,}500 graphs; the maximum degree is the mean over graphs of each graph's largest degree.}
\label{tab:data}
\begin{tabular}{@{}llrrrr@{}}
\toprule
Data set & Problems & $|V|$ & $|E|$ & mean degree & max.\ degree\\
\midrule
BA-small & MaxCut, MDS & 200--300 & 984 & 7.9 & 54\\
BA-large & MaxCut, MDS & 800--1200 & 3{,}989 & 8.0 & 111\\
RB-small & MIS & 200--264 & 4{,}027 & 35.3 & 65\\
RB-small, complements & maximum clique & 200--264 & 21{,}855 & 191.0 & 212\\
RB-large & MIS & 800--1200 & 49{,}799 & 98.3 & 184\\
\bottomrule
\end{tabular}
\end{table}
\subsection{Graph families for generalization}
\label{app:ood-data}

We evaluate models trained on BA-small (MaxCut and MDS)
and RB-small (MIS) on unseen graph families without
retraining or fine-tuning. These include Holme--Kim,
Erd\H{o}s--R\'enyi, random regular, Watts--Strogatz,
and random geometric graphs, as well as 14 unit-weight
instances from Gset for MaxCut.

Each synthetic family contains 100 graphs with 200--300
vertices before removing isolated vertices, except for
ER-[700--800], which contains 32 larger graphs.
The complete generation procedures, distribution parameters,
random seeds, and Gset preparation scripts are available
in our \href{https://github.com/Idriss-Malek/NCACO/blob/main/ncaco/ood_data.py}
{GitHub repository}.

The reference objective is the optimum when certified by
Gurobi within 60 seconds, and otherwise the best solution
found by any evaluated method. For Gset, we use the
published best-known cuts~\citep{benlic2013breakout}.

\section{Examples of rollouts of \ours{}}
\label{app:rollouts}

\begin{figure}[htbp]
\centering
\includegraphics[width=0.5\linewidth]{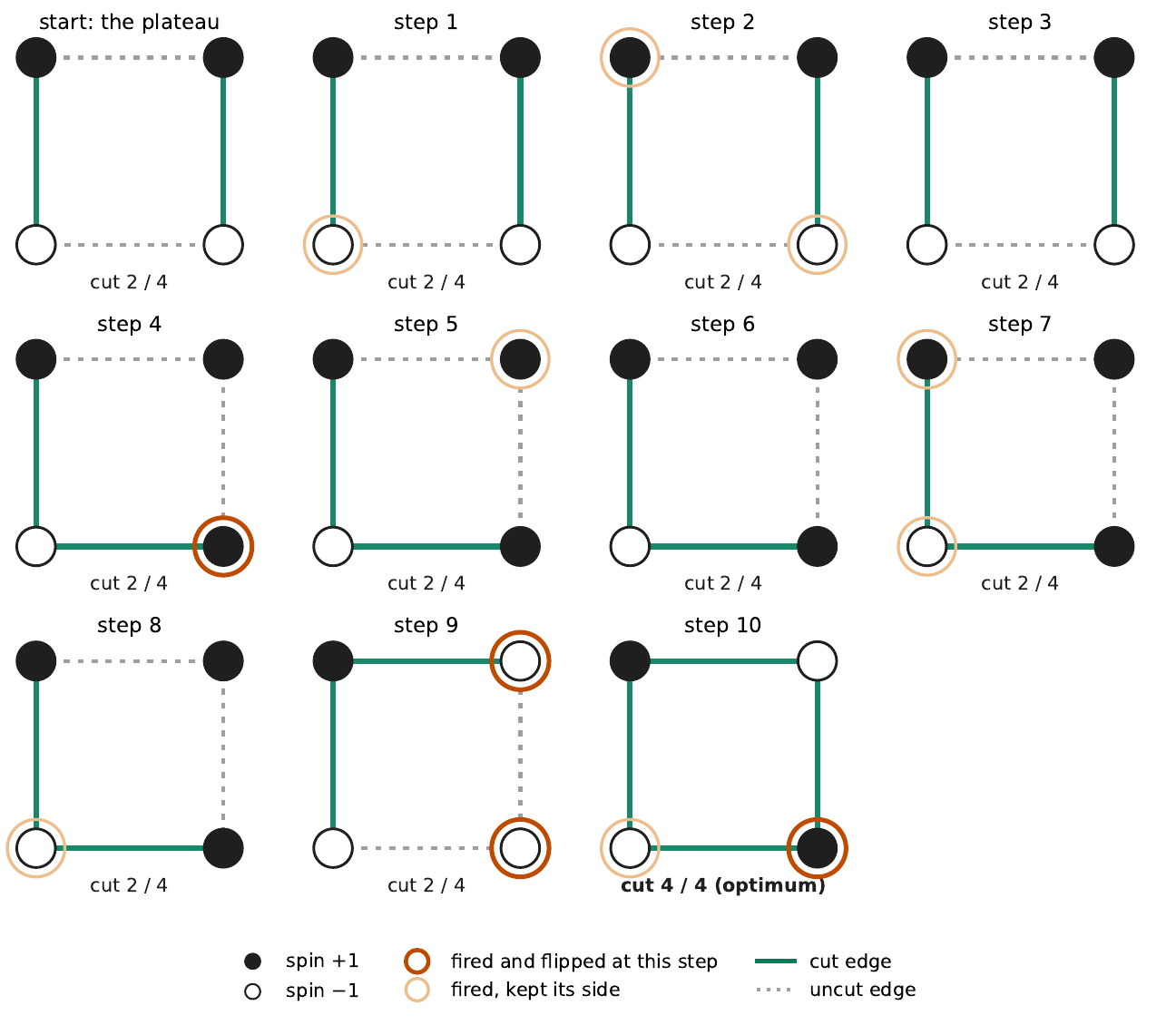}
\caption{The 4-cycle from the plateau of \cref{sec:level2}, $s=(+,+,-,-)$, where every flip is neutral and greedy descent never moves.}
\label{fig:rollout-4cycle}
\end{figure}

\begin{figure}[htbp]
\centering
\includegraphics[width=0.72\linewidth]{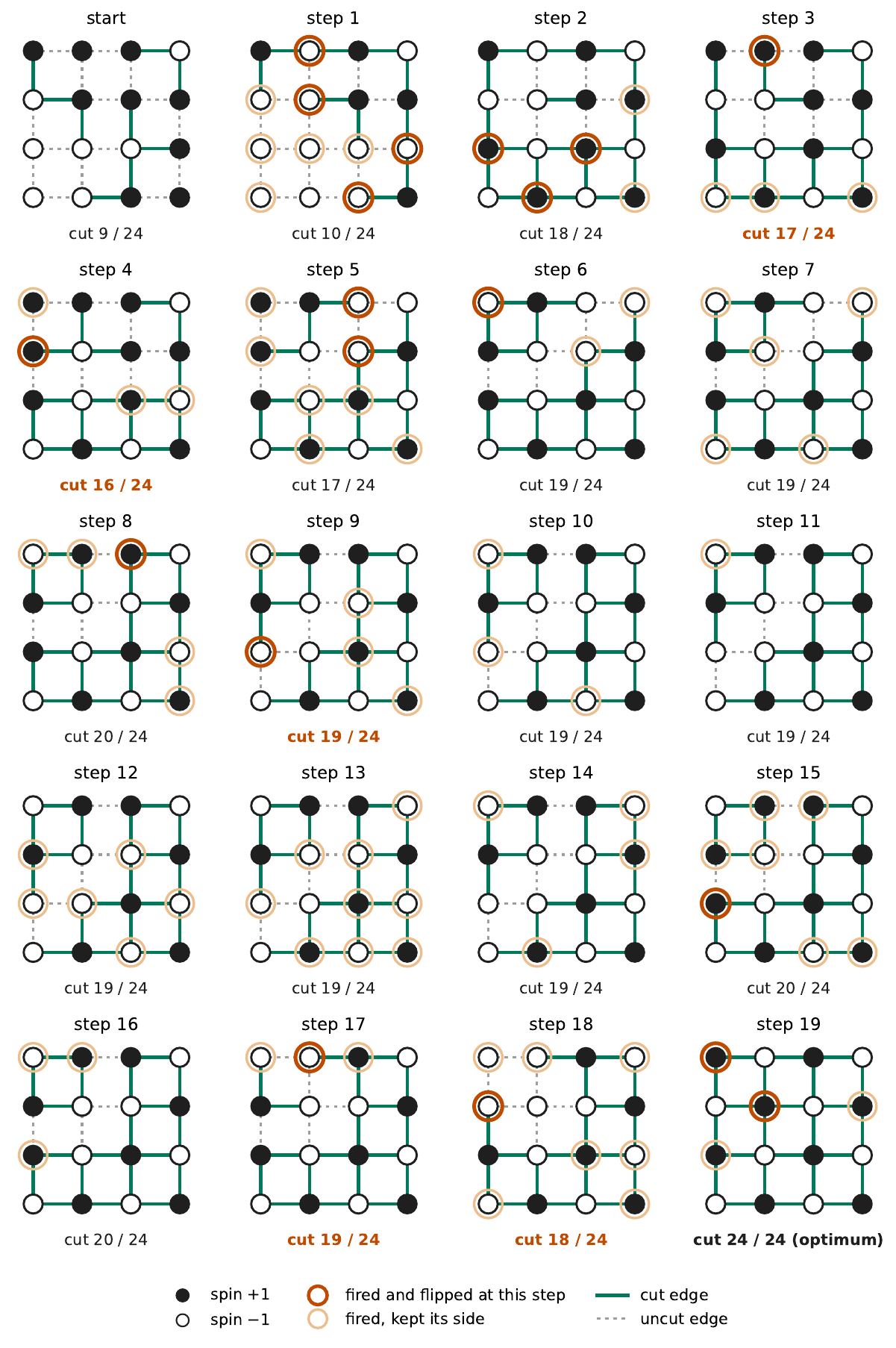}
\caption{One full unroll on a $4\times4$ grid, whose optimum is the checkerboard (cut 24).}
\label{fig:rollout-grid}
\end{figure}

\begin{figure}[htbp]
\centering
\includegraphics[width=0.95\linewidth]{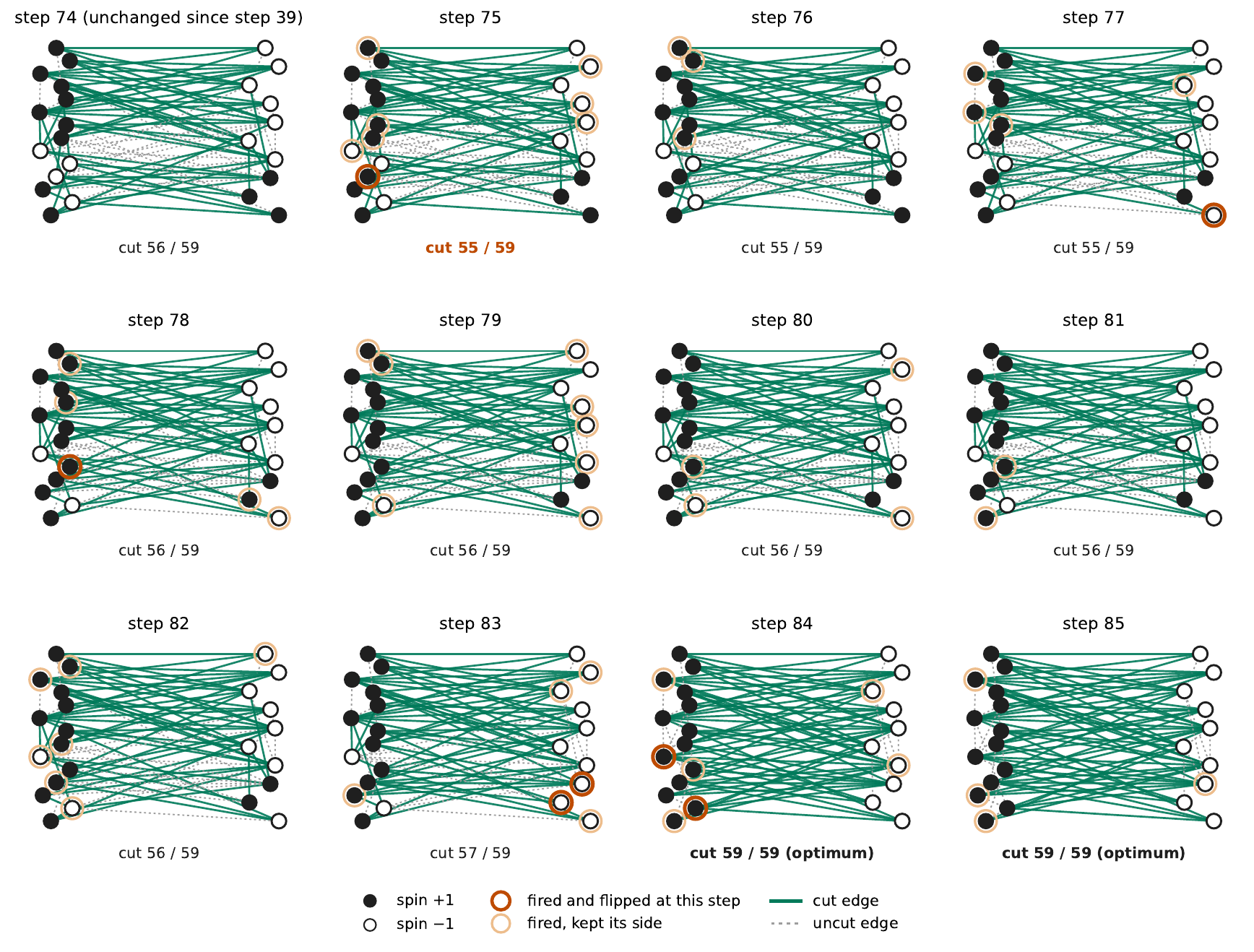}
\caption{Escape from a 1-flip optimum on a Barab\'asi--Albert graph with 24 vertices, whose optimum cut is 59. Vertices are placed by their side in the optimum (left: $+1$). The rollout was stuck in a 1-flip optimum with cut 56 from step 39 to step 74.}
\label{fig:rollout-escape}
\end{figure}

\begin{figure}[h]
\centering
\includegraphics[width=0.72\linewidth]{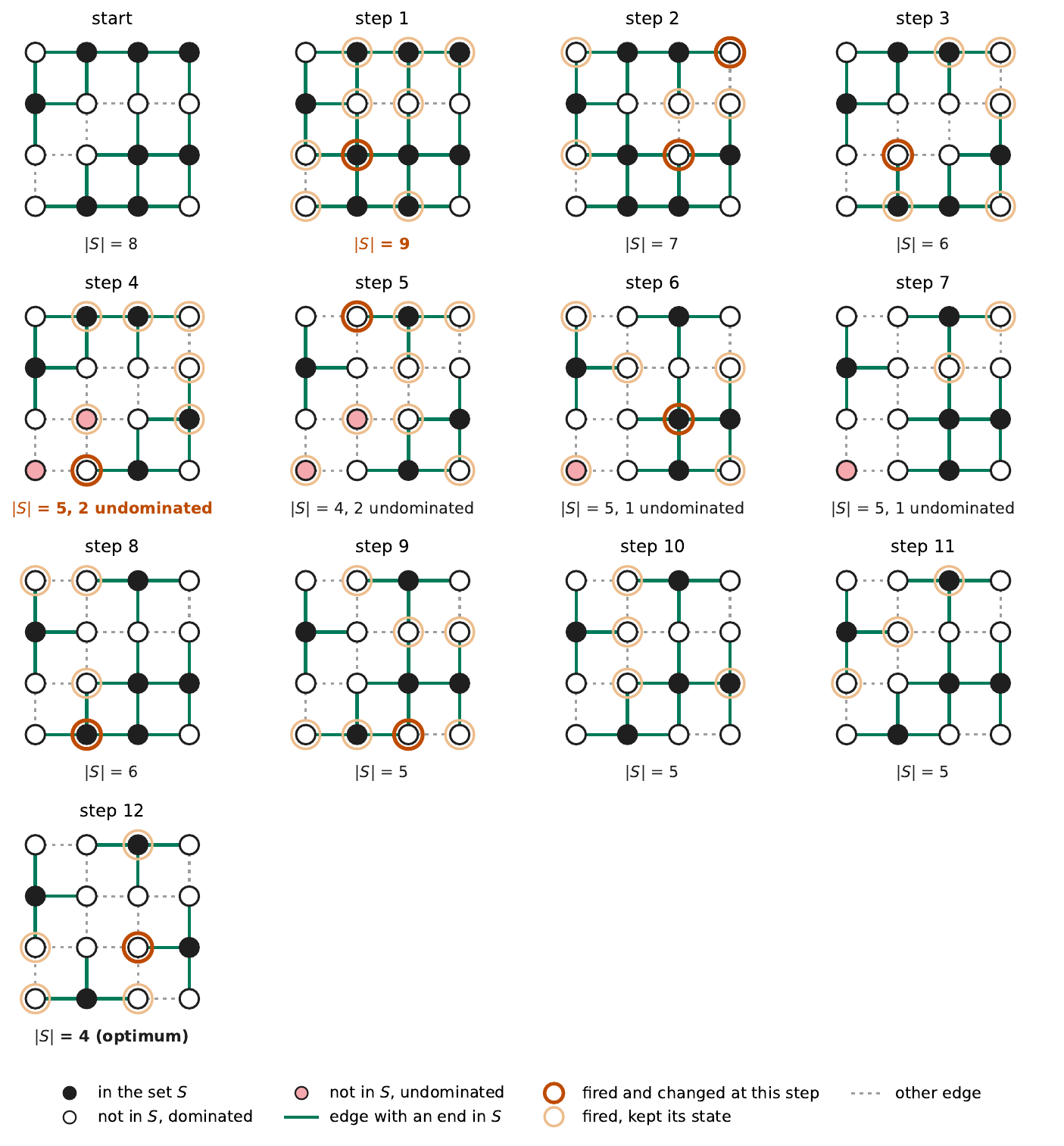}
\caption{One full unroll of the minimum dominating set model trained on BA-small graphs, on the $4\times4$ grid of \cref{fig:rollout-grid}.}
\label{fig:rollout-mds-grid}
\end{figure}

\Cref{fig:rollout-4cycle,fig:rollout-grid,fig:rollout-escape} show single rollouts of the MaxCut model trained on BA-small graphs, with the inference settings of \cref{sec:level4}. Cuts in orange mark steps that lowered the cut. \Cref{fig:rollout-mds-grid} shows a rollout of the minimum dominating set model, also trained on BA-small graphs, on the same grid as \cref{fig:rollout-grid}.

\section{Ablations}
\subsection{Per-step loss}
Intuitively, a per-step loss can encourage the model to have a positive evolution at each step which resembles greedy descent. So, we claim that using a per-step loss would decrease performance. \cref{tab:abl-loss} supports this claim.
\begin{table}[h]
\centering
\footnotesize
\setlength{\tabcolsep}{3pt}
\caption{Loss at the end of the unroll against a loss averaged over every step of the unroll, on MaxCut BA-small (dataset seed 123, one training per row, same recipe otherwise). Mean of per-graph gap to the reference (\%), $100\,(\mathrm{reference}-\mathrm{value})/\mathrm{reference}$, over the 500 test graphs $\pm$ its standard error. Lower is better. The reference of a graph is the best value found by any method of the main tables or of this table.}
\label{tab:abl-loss}
\begin{tabular}{lrr}
\toprule
Training loss & fast ($128{\times}256$) & medium ($128{\times}512$) \\
\midrule
End of unroll (ours) &  0.019 {\scriptsize$\pm$0.003} & 0.0095 {\scriptsize$\pm$0.0017} \\

Every step &  0.054 {\scriptsize$\pm$0.006} & 0.0405 {\scriptsize$\pm$0.0047} \\
\bottomrule
\end{tabular}
\end{table}

\subsection{Learned rule}
To separate the contribution of the inference protocol to the performance from the contribution of the learned rule, we compare on the same inference protocol the learned rule and a hand-designed Metropolis rule. \cref{tab:abl-rule-large} provides the results of this comparison.
\begin{table*}[!t]
\centering
\footnotesize
\setlength{\tabcolsep}{3pt}
\caption{The learned rule against Metropolis dynamics in the same harness  on the large graphs.  Mean of per-graph gap to the reference (\%), $100\,|\mathrm{reference}-\mathrm{value}|/\mathrm{reference}$, averaged over the three seeds $\pm$ the standard deviation over the seeds. Lower is better. Settings as in the results tables. 1 rollout is $K{=}1$, $D{=}1024$.}
\label{tab:abl-rule-large}
\begin{tabular}{llrrr}
\toprule
Task & Rule & 1 rollout & fast & medium \\
\midrule
MaxCut BA-large & NCA-CO (learned) & \textbf{0.60} {\scriptsize$\pm$0.03} & \textbf{0.073} {\scriptsize$\pm$0.013} & \textbf{0.052} {\scriptsize$\pm$0.013} \\
 & Metropolis & 1.45 {\scriptsize$\pm$0.02} & 0.414 {\scriptsize$\pm$0.012} & 0.350 {\scriptsize$\pm$0.008} \\
\midrule
MaxCut Gset & NCA-CO (learned) & \textbf{0.59} {\scriptsize$\pm$0.15} & \textbf{0.33} {\scriptsize$\pm$0.16} & \textbf{0.24} {\scriptsize$\pm$0.10} \\
 & Metropolis & 5.60 {\scriptsize$\pm$0.40} & 1.60 {\scriptsize$\pm$0.28} & 1.59 {\scriptsize$\pm$0.11} \\
\midrule
MDS BA-large & NCA-CO (learned) & \textbf{1.30} {\scriptsize$\pm$0.06} & \textbf{0.49} {\scriptsize$\pm$0.06} & \textbf{0.39} {\scriptsize$\pm$0.02} \\
 & Metropolis & 2.84 {\scriptsize$\pm$0.05} & 0.84 {\scriptsize$\pm$0.05} & 0.68 {\scriptsize$\pm$0.04} \\
\midrule
MIS RB-large & NCA-CO (learned) & \textbf{8.67} {\scriptsize$\pm$0.27} & \textbf{3.41} {\scriptsize$\pm$0.27} & \textbf{2.98} {\scriptsize$\pm$0.34} \\
 & Metropolis & 14.67 {\scriptsize$\pm$0.28} & 6.61 {\scriptsize$\pm$0.14} & 5.05 {\scriptsize$\pm$0.17} \\
\bottomrule
\end{tabular}
\end{table*}
\end{document}